\documentclass[11pt]{article}
\usepackage[a4paper,margin=2.6cm]{geometry}
\usepackage[T1]{fontenc}
\usepackage[utf8]{inputenc}
\usepackage{lmodern,microtype}
\usepackage{amsmath,amssymb,amsthm}
\usepackage{booktabs,array}
\usepackage[tableposition=top]{caption}
\usepackage{tikz}
\usetikzlibrary{positioning,arrows.meta,shapes.geometric}
\usepackage[numbers,sort&compress]{natbib}
\usepackage[hidelinks]{hyperref}
\hypersetup{
  pdftitle={Arguing about Responsibility: Defeasible Responsibility Attribution in Probabilistic Multiagent Systems with Imperfect Information (Full Version)},
  pdfauthor={Chunyan Mu, Muhammad Najib, Nir Oren}}
\usepackage{cleveref}
\crefname{section}{Section}{Sections}
\Crefname{section}{Section}{Sections}
\crefname{example}{Example}{Examples}
\Crefname{example}{Example}{Examples}
\crefname{definition}{Definition}{Definitions}
\Crefname{definition}{Definition}{Definitions}
\crefname{lemma}{Lemma}{Lemmas}
\Crefname{lemma}{Lemma}{Lemmas}
\crefname{proposition}{Proposition}{Propositions}
\Crefname{proposition}{Proposition}{Propositions}
\crefname{theorem}{Theorem}{Theorems}
\Crefname{theorem}{Theorem}{Theorems}
\crefname{remark}{Remark}{Remarks}
\Crefname{remark}{Remark}{Remarks}
\usepackage{xspace}

\newcommand{\icsg}{{\rm iCSG}\xspace}
\newcommand{\iecsg}{{\rm iECSG}\xspace}
\newcommand{\ACT}{\mathrm{Act}}
\newcommand{\AG}{\mathrm{Ag}}
\newcommand{\AP}{\mathrm{Ap}}
\newcommand{\dist}{{\sf{Dist}}}
\newcommand{\prob}{{\mathbb{P}}}
\newcommand{\NAT}{\mathbb{N}}
\newcommand{\EEE}{\mathcal{E}}
\newcommand{\FFF}{\mathcal{F}}
\newcommand{\GGG}{\mathcal{G}}
\newcommand{\MMM}{\mathcal{M}}
\newcommand{\OOO}{\mathcal{O}}
\newcommand{\HHH}{\mathcal{H}}
\newcommand{\Oc}{\mathcal{O}^{\mathrm c}}
\newcommand{\F}{\Diamond}
\newcommand{\G}{\Box}
\renewcommand{\vec}[1]{\overrightarrow{#1}}
\newcommand{\strElm}{\sigma}
\newcommand{\strpElm}{\vec{\sigma}}
\newcommand{\jact}{\vec{a}}

\newcommand{\blame}{\mathsf{Blame}}
\newcommand{\adj}{\mathsf{J}}
\newcommand{\cresp}{\mathrm{CR}}
\newcommand{\dresp}{\mathrm{DCR}}
\newcommand{\degr}{\mathrm{DR}}
\newcommand{\Fault}{\mathsf{Fault}}
\newcommand{\Fore}{\mathsf{Fore}}
\newcommand{\Rec}{\mathrm{Rec}}

\newcommand{\ie}{i.e., }
\newcommand{\eg}{e.g., }
\newcommand{\false}{{\tt{false}}}

\newcommand{\crash}{{\textit{crash}}}
\newcommand{\coll}{{\textsf{coll}}}
\newcommand{\icy}{{\textsf{icy}}}
\newcommand{\dry}{{\textsf{dry}}}
\newcommand{\safe}{{\textsf{safe}}}

\usepackage{aliascnt}
\theoremstyle{plain}
\newtheorem{theorem}{Theorem}
\newaliascnt{lemma}{theorem}
\newtheorem{lemma}[lemma]{Lemma}
\aliascntresetthe{lemma}
\newaliascnt{proposition}{theorem}
\newtheorem{proposition}[proposition]{Proposition}
\aliascntresetthe{proposition}
\theoremstyle{definition}
\newtheorem{definition}{Definition}
\newtheorem{example}{Example}
\newtheorem{remark}{Remark}

\newcommand{\intuition}{\paragraph{Intuition.}}
\tikzset{
  st/.style={draw,ellipse,minimum height=7mm,inner sep=2pt,font=\small},
  bx/.style={draw,rounded corners=2pt,align=center,font=\small,inner sep=4pt},
  tr/.style={-{Stealth[length=2mm]}},
  lb/.style={font=\footnotesize,align=center}
}

\title{Arguing about Responsibility:\\ Defeasible Responsibility Attribution in\\ Probabilistic Multiagent Systems with Imperfect Information\\[1ex] {\large (Full Version)}}
\author{Chunyan Mu\textsuperscript{1}\quad Muhammad Najib\textsuperscript{2}\quad Nir Oren\textsuperscript{1}\\[1ex]
\small \textsuperscript{1}University of Aberdeen, United Kingdom\quad \textsuperscript{2}Heriot-Watt University, United Kingdom\\
\small \texttt{chunyan.mu@abdn.ac.uk, m.najib@hw.ac.uk, n.oren@abdn.ac.uk}}
\date{}

\begin{document}
\maketitle

\begin{abstract}
Responsibility attribution in probabilistic multi-agent systems is not purely causal: two agents may contribute equally to an undesirable outcome, yet deserve different responsibility verdicts because they had different information. We study responsibility in concurrent stochastic games with imperfect information, augmented with records of agents' perceptions. We separate causal contribution, measured by a Shapley-style counterfactual measure applied to policies and to individual acts on a realised run, from blameworthiness, determined defeasibly by an external adjudicator. The adjudicator observes the run and the recovered records, but not the agents' sensors, and assesses causation, fault (whether a foreseeably safer act was available), and foreseeability at each decision point. Conflicting records induce alternative scenarios, and the verdict is responsible, contested, or not responsible. Under stated conditions on the records, the verdict is sound, optimal behaviour never incurs responsibility, and agents have an incentive to retain records. Computationally, fault assessment reduces to partially observable Markov decision processes (POMDPs), and contribution assessment to decentralised POMDPs. With unrestricted sensing claims, determining the verdict is coNP- or NP-complete already for one-step runs.

\medskip\noindent
This is the full version of a paper accepted at the 26th International Conference on Autonomous Agents and Multiagent Systems (AAMAS 2027). It contains all proofs, together with further examples, explanations and discussion. Definitions~1--12 and results~1--14 carry the same numbers as in the conference version; examples are numbered differently.
\end{abstract}

\tableofcontents

\section{Introduction}
\label{sec:intro}

We develop a formal framework for responsibility attribution in probabilistic multi-agent systems with imperfect information. The framework separates two questions that are often conflated: how much an agent causally contributes to an undesirable outcome, and whether that contribution warrants holding the agent responsible. Our research question is: \textit{how can responsibility be defeasibly attributed and contested in stochastic multi-agent systems with imperfect information, by combining Shapley-style causal contribution with argumentation about agents' fault, knowledge, and the available evidence?}

\begin{example}
\label{eg:junction}
Two autonomous vehicles, $1$ and $2$, approach an uncontrolled junction. The road surface is either icy or dry, and this determines how dangerous it is to proceed. Agent $2$ has a clear view of the surface, but a parked delivery truck blocks agent $1$'s view, so agent $1$ cannot tell whether the road is icy or dry. Each agent chooses either to \emph{give way} ($\mathsf g$) or to \emph{proceed} ($\mathsf p$). If either agent gives way, the crossing is safe; if both proceed, a collision occurs with probability $0.9$ if the road is icy, but only $0.3$ if it is dry.

Because agent $1$ cannot distinguish the two cases, it must respond to both in the same way; it cannot, for instance, become more cautious specifically because the road is icy. This asymmetry in what each agent can \emph{perceive}, rather than merely in what each agent \emph{does}, is important for responsibility attribution.
\end{example}

Suppose that both vehicles follow policies that proceed with positive probability and that, on the observed run, a collision occurs. A counterfactual, Shapley-based measure of causal contribution~\cite{MuNajib26} assigns both vehicles the same contribution: each was necessary for the collision, since, had either given way, it could not have occurred.

However, the vehicles are not epistemically symmetric. Agent $2$ can see the surface and condition its behaviour on it, whereas agent $1$ cannot distinguish the icy road from the dry one. The same causal contribution need not therefore give the same basis for blame. Agent $1$ can offer an excuse, ``\emph{I could not have known}''. That excuse is itself defeasible. Whether it succeeds depends on how much risk agent $1$ could foresee (it did know it was crossing an uncontrolled junction blind), on the threshold of foreseeable risk for which agents are answerable, and on what an adjudicator can actually show. The adjudicator is external: it cannot inspect the vehicles' sensors or policies, only the reconstructed run and whatever records were recovered. Consequently, agent $2$, which could see the ice, may escape blame if no record shows what it observed. Over several steps, sensing also shapes causation: an early act matters only if those who act later cannot compensate for it, which depends on what they can see.

We therefore separate responsibility analysis into two levels. The \emph{causal level} measures how much behaviour contributed to the probability of an undesirable outcome. The \emph{defeasible level} decides whether a contribution warrants blame, given whether a foreseeably safer act was available, what risk the agent could foresee, the records available to an adjudicator, and any justification. The first level says \emph{how much}; the second says \emph{whether}. Imperfect information enters both: it limits what agents could later do to compensate for an act, and what they could know when acting.

\paragraph{Contributions.}
Shapley-based responsibility and contribution under partial observability have been studied before~\cite{MuNajib26,BaierFM21ijcai,TriantafyllouSR22}. There, what agents observe is given; blame under uncertainty about agents' \emph{policies} is studied in~\cite{TriantafyllouSR21}. What we add is the treatment of evidence about \emph{sensing}: an adjudicator who knows neither the agents' sensors nor their policies, and who must reason from records of disputed provenance.

First, we introduce evidence-augmented concurrent stochastic games with imperfect information, in which agents' perceptions leave records, certified or not (\Cref{sec:model}). We extend the Shapley-based causal degree of~\cite{MuNajib26} to observation-based strategies, and show that imperfect information affects it only beyond horizon one (\Cref{sec:resp}).
Second, we give a defeasible verdict on multi-step runs, reached by an external adjudicator who sees the run and the recovered records but not the agents' sensors or policies (\Cref{sec:argumentation}). At each decision point, blame requires \emph{causation} (the act contributed to risk that later agents could no longer remove), \emph{fault} (a foreseeably safer act was available, under a public prior) and \emph{foreseeability}. Conflicting records are resolved into scenarios, and the verdict is \emph{contested} when scenarios disagree.
Third, we show that, under stated conditions on the records, the verdict is sound and complete, an agent acting optimally is never held responsible, and agents have an incentive to retain records.
Finally, we show that fault and foreseeability reduce to single-agent finite-horizon partially observable Markov decision processes (POMDPs), and contributions to decentralised POMDPs (Dec-POMDPs). Unrestricted sensing claims make the verdict coNP- or NP-complete already for one-step runs (\Cref{sec:computation}).

\paragraph{Outline.}
\Cref{sec:model} defines the model and records. \Cref{sec:resp} defines contribution for policies. \Cref{sec:argumentation}, the core of the paper, defines the verdict on a run and proves its properties, with worked examples in \Cref{sec:examples}. \Cref{sec:computation} studies computation. \Cref{sec:discussion} discusses the modelling choices and where the inputs come from. \Cref{sec:related,sec:conclusion} cover related work and conclusions. \Cref{app:notation} collects the notation.

\section{Evidence-augmented Concurrent Stochastic Games}
\label{sec:model}

We model multi-agent systems as concurrent stochastic games with imperfect information, augmented with records of what agents perceived. For a finite set $X$, $\dist(X)$ is the set of probability distributions over $X$.

\begin{definition}
\label{def:csg}
A \emph{concurrent stochastic game with imperfect information} (\icsg) is a tuple $\GGG = (\AG, S,(\ACT_i)_{i \in \AG}, d, \delta, (\sim_i)_{i \in \AG})$ where:
$\AG=\{1, \dots, n\}$ is a finite set of \emph{agents};
$S$ is a finite set of \emph{states};
$\ACT_i$ is a finite set of \emph{actions} of agent $i$;
the \emph{protocol} assigns to each $i$ and $s$ a non-empty set $d(i,s) \subseteq \ACT_i$ of \emph{available actions}, and $d(s) = \prod_{i \in \AG} d(i,s)$ is the set of \emph{joint actions} at $s$;
the \emph{transition function} $\delta$ gives, for each $s$ and $\jact \in d(s)$, a distribution $\delta(s,\jact)\in\dist(S)$ over successors; and
each \emph{observation relation} $\sim_i \subseteq S \times S$ is an equivalence relation, where $s \sim_i s'$ means that agent $i$ cannot distinguish $s$ from $s'$. We write $[s]_i$ for the class of $s$, and $\jact(i)$ for agent $i$'s action in $\jact$.
\end{definition}
We assume \emph{uniformity}: $s \sim_i s'$ implies $d(i,s)=d(i,s')$.
A \emph{history} is a sequence $\pi=s_0\,\jact_0\,s_1\cdots\jact_{t-1}\,s_t$ with $\jact_u\in d(s_u)$ and $\delta(s_u,\jact_u)(s_{u+1})>0$; its length is $t$ and its last state is $s_t$. 
A \emph{run} is a history of length $k$, the bound of the designated outcome (\Cref{def:logic}).
Agent $i$'s \emph{view} of $\pi$ is $[s_0]_i\,\jact_0(i)\,[s_1]_i\cdots\jact_{t-1}(i)\,[s_t]_i$: the agent remembers what it observed and what it did.
\begin{definition}
\label{def:strategy}
A \emph{strategy} of agent $i$ maps each history $\pi$ to a distribution $\strElm_i(\pi)\in\dist(d(i,s_t))$, and is \emph{observation-based}: histories with the same view for $i$ receive the same distribution. It is \emph{memoryless} if $\strElm_i(\pi)$ depends only on the last state. A \emph{profile} is a tuple $\strpElm=(\strElm_1, \ldots, \strElm_n)$, and $\strpElm_C = (\strElm_i)_{i \in C}$ for $C \subseteq \AG$.
\end{definition}
Memoryless strategies model implemented, state-based policies, as in~\cite{MuNajib26}; strategies with recall model what an agent could do with everything it has observed. Views have a length, so an agent with recall also knows how many steps have passed. Uniformity is needed for observation-based strategies to make sense: if two states look the same to an agent, the agent must have the same actions available in both, or else the available actions would tell them apart.

\begin{definition}
\label{def:model}
An \emph{evidence-augmented} \icsg (\iecsg) is a tuple $\MMM = (\GGG, \AP, \EEE, L, \eta)$, where $\GGG$ is an \icsg; $\AP$ is a finite non-empty set of atomic propositions; $L: S \to 2^\AP$ is a labelling function; $\EEE=\biguplus_{i\in\AG}\EEE_i$ is a finite set of \emph{records}, where $\EEE_i$ contains the records of agent $i$'s perceptions; and $\eta: S \to 2^{\EEE}$ gives the records produced at each state.
Each record $e \in \EEE_i$ carries a \emph{claimed time} $u$ and a \emph{claimed content} $c(e) \subseteq S$: it claims that at time $u$ agent~$i$ could rule out every state outside $c(e)$. It may also be flagged \emph{complete}, claiming in addition that $i$ could rule out no state in $c(e)$, so that $c(e)$ is exactly what $i$ observed.
On a run $s_0 \jact_0 s_1 \cdots s_k$, a record $e \in \EEE_i$ claimed at time $u$ is \emph{faithful} if $e \in \eta(s_u)$ and $[s_u]_i \subseteq c(e)$, with equality if $e$ is flagged complete. 
A subset $\EEE^{\mathrm c} \subseteq \EEE$ consists of \emph{certified} records (\eg signed and timestamped by a tamper-evident recorder); on every run, each retained certified record is faithful. Other records may be faulty or tampered with.
\end{definition}
\intuition
Three layers should be kept apart. The relation $\sim_i$ is what agent $i$'s sensors can distinguish. The map $\eta$ says which traces that sensing leaves in the world. The retained records are the part of those traces, possibly mixed with faulty or forged ones, that somebody can later put on the table. The first layer is private to the agent; only the last is evidence. The content $c(e)$ is written as a set of states because that is the common currency of observation relations: ``the camera showed ice'' and ``the camera showed nothing useful'' both become statements about which states were still possible for the agent.

A plain record is a claim in one direction only: the agent could tell \emph{at least} this much. It can refute the excuse ``I could not see'', but it cannot support it. A complete record also claims that the agent could tell \emph{no more}, and so can show that it could not see.

Records are what an investigator may recover about agents' perceptions, such as event-data-recorder logs or camera frames. A record's claims, flag and certification can be read by whoever holds it; $\sim_i$, which describes an agent's sensing, is internal to the agent.

\begin{example}[Records]
\label{eg:records}
In \Cref{eg:junction}, a camera frame of agent $2$ that shows ice has content $\{\icy\}$. It refutes the excuse ``I could not see the surface'', since a blind sensor could not have ruled out the dry road. A frame of agent $1$ that shows its view blocked has content $\{\icy,\dry\}$. Unflagged, it says little: a sensor that sees the surface also rules out everything outside $\{\icy,\dry\}$. Flagged complete, it establishes that agent $1$ could \emph{not} see.
\end{example}
We impose no integrity or completeness constraint on uncertified records: they may be wrong or forged, and \Cref{sec:argumentation} reasons about them. Records describe \emph{sensing}, not knowledge. A complete record states what an agent perceived at one time; what the agent knew follows from its whole view, \ie from everything it observed and did up to then. In the terms used below, a record constrains the \emph{hypothesis} about an agent's sensor, whereas the agent's knowledge at time $t$ is computed from that hypothesis and the entire history. Records claimed at different times jointly constrain one and the same relation, since a hypothesis is a model of the sensor and not a separate claim for each step.

\begin{definition}[Bounded formulas]
\label{def:logic}
The \emph{state formulas} $\alpha$ and the \emph{bounded path formulas} $\psi$ are given by
\[
\alpha ::= p \mid \lnot\alpha \mid \alpha\land\alpha
\qquad\text{and}\qquad
\psi ::= \F^{\leq k}\alpha \mid \G^{\leq k}\alpha ,
\]
with $p \in \AP$ and $k \in \NAT$, where $k$ is the \emph{bound} of $\psi$. State formulas are interpreted via $L$. For a state sequence $s_0\cdots s_k$,
$\F^{\leq k}\alpha$ holds iff $s_t \models \alpha$ for some $t \le k$, and
$\G^{\leq k} \alpha$ iff $s_t \models \alpha$ for all $t \le k$.
\end{definition}

A designated \emph{undesirable outcome} $\varphi$ with bound $k\ge1$ is fixed throughout. A history of length $k$ satisfies $\varphi$ if its state sequence does. \Cref{sec:resp,sec:argumentation} use only that satisfaction is determined by the length-$k$ prefix, so their definitions apply to any such event; the algorithms of \Cref{sec:computation} assume $\F$ or $\G$.

\begin{definition}
\label{def:prob}
For a profile $\strpElm$ and a history $\pi$ of length $t\le k$, $\prob^{\strpElm}(\varphi\mid\pi)$ is the sum, over all histories $\pi'=s'_0\,\jact'_0\cdots s'_k$ of length $k$ that extend $\pi$ and satisfy $\varphi$, of
$\prod_{u=t}^{k-1}\bigl(\prod_{j\in\AG}\strElm_j(\pi'_{\le u})(\jact'_u(j))\bigr)\cdot\delta(s'_u,\jact'_u)(s'_{u+1})$,
where $\pi'_{\le u}$ is the prefix of $\pi'$ of length $u$. We write $\prob^{\strpElm}_s(\varphi)$ for $\prob^{\strpElm}(\varphi\mid s)$.
\end{definition}
For memoryless profiles, this is the probability of $\varphi$ in the induced Markov chain~\cite{Baier2008}.

\begin{figure}[t]
\centering
\begin{tikzpicture}[node distance=12mm and 26mm]
\node[st] (icy) {$\icy$};
\node[st,below=14mm of icy] (dry) {$\dry$};
\node[st,right=48mm of icy] (coll) {$\coll$};
\node[st,right=48mm of dry] (safe) {$\safe$};
\draw[tr] (icy) -- node[lb,above] {$(\mathsf p,\mathsf p)$: $0.9$} (coll);
\draw[tr] (icy) -- node[lb,pos=.27,above right=-1mm and -1mm] {$(\mathsf p,\mathsf p)$: $0.1$; else $1$} (safe);
\draw[tr] (dry) -- node[lb,pos=.27,below right=-1mm and -1mm] {$(\mathsf p,\mathsf p)$: $0.3$} (coll);
\draw[tr] (dry) -- node[lb,below] {$(\mathsf p,\mathsf p)$: $0.7$; else $1$} (safe);
\draw[dashed] (icy) -- node[lb,left] {$\sim_1$} (dry);
\end{tikzpicture}
\caption{The junction of \Cref{eg:model}. The dashed line shows what agent~$1$ cannot distinguish; agent~$2$ distinguishes all states.}
\label{fig:junction}
\end{figure}
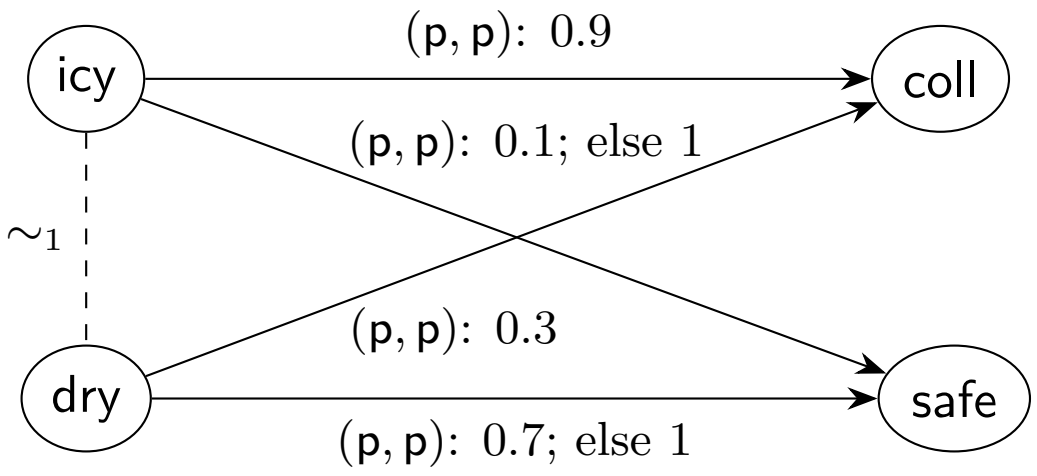

\begin{example}
\label{eg:model}
We formalise \Cref{eg:junction} (\Cref{fig:junction}). Let $S=\{\icy,\dry,\coll,\safe\}$ and $\ACT_1=\ACT_2=\{\mathsf g,\mathsf p\}$. From $\icy$, the joint action $(\mathsf p,\mathsf p)$ leads to $\coll$ with probability $0.9$ and to $\safe$ otherwise; from $\dry$ it leads to $\coll$ with probability $0.3$. Every other joint action leads to $\safe$. The states $\coll$ and $\safe$ are absorbing. Agent $1$'s observation relation relates $\icy$ and $\dry$ only; agent $2$'s is the identity. Let $L(\coll)=\{\crash\}$, $L(s)=\emptyset$ otherwise, and $\varphi = \F^{\le 1} \crash$. Agent $1$ cannot condition on the surface; suppose that it proceeds with probability $0.5$ at both $\icy$ and $\dry$, while agent $2$ proceeds with probability $0.8$ at $\icy$ and $1$ at $\dry$. Only $(\mathsf p,\mathsf p)$ can reach $\coll$, so
$\prob^{\strpElm}_{\icy}(\varphi) = 0.5 \cdot 0.8 \cdot 0.9 = 0.36$ and
$\prob^{\strpElm}_{\dry}(\varphi) = 0.5 \cdot 1 \cdot 0.3 = 0.15$.
\end{example}

\section{Causal Contribution}
\label{sec:resp}

Fix an \iecsg $\MMM$, an initial state $s$, and the outcome $\varphi$. This section defines a \emph{policy-level} measure: how much an agent's strategy, as deployed, contributes to the probability of $\varphi$. It needs no realised run, so it supports auditing policies independently of any incident, and it directly extends~\cite{MuNajib26}. \Cref{sec:argumentation} applies the same construction, a minimising characteristic function and its Shapley value, to individual acts on a realised run; only that act-level measure enters the verdict. Let $\Sigma_i$ be a class of observation-based strategies of agent $i$: either all memoryless ones or all ones with recall (\Cref{def:strategy}). All results in this section hold for both classes unless stated otherwise. Write $\Sigma_C=\prod_{i\in C}\Sigma_i$ and $\Sigma_{-A}=\Sigma_{\AG\setminus A}$. Up to the bound $k$, each $\Sigma_i$ is a compact product of simplices and $\prob_s^{\strpElm}(\varphi)$ is polynomial in the strategy probabilities, so the minima below are attained.

\begin{definition}[Characteristic function and causal contribution]
\label{def:cr}
Fix a \emph{realised} profile $\strpElm^\circ \in \Sigma_{\AG}$. For $A \subseteq \AG$, let
\[
v_{s,\varphi,\strpElm^\circ}(A)=\min_{\strpElm_{-A}\in\Sigma_{-A}}\prob_s^{(\strpElm^\circ_A,\strpElm_{-A})}(\varphi)
\]
be the least probability of $\varphi$ when the agents in $A$ keep their realised strategies and the others deviate within their observation constraints. The state $s$, the outcome $\varphi$ and the profile $\strpElm^\circ$ are fixed, and only the strategies of the agents outside $A$ vary; we write $v(A)$ from now on. The \emph{causal contribution} of $i$ is the Shapley value
\[
    \cresp_i(\varphi)
    =
    \sum_{A\subseteq\AG\setminus\{i\}}
    \frac{|A|!\,(n-|A|-1)!}{n!}
    \bigl(
        v(A\cup\{i\})-v(A)
    \bigr).
\]
\end{definition}
The minimisation is counterfactual rather than behavioural: it does not assume that agents actually minimise $\varphi$.

\intuition
Read $v(A)$ as the risk that is already locked in once the agents in $A$ behave as they did: even if everybody else had done their best to avoid the outcome, this much would have remained. If $v(A\cup\{i\})$ exceeds $v(A)$, then $i$'s policy locks in additional risk that the others could no longer remove. The Shapley value averages this marginal effect over all orders in which the agents could be added, so that no agent is favoured by the order. For two agents $i\ne j$,
\[
\cresp_i(\varphi)=\tfrac12\bigl(v(\{i\})-v(\emptyset)\bigr)+\tfrac12\bigl(v(\{i,j\})-v(\{j\})\bigr).
\]

\begin{proposition}[Conservative extension]
\label{prop:conservative}
For memoryless strategies, if every $\sim_i$ is the identity, then $\cresp_i(\varphi)$ coincides with the causal degree $D_i(\strpElm^\circ,\varphi)$ of~\cite{MuNajib26}.
\end{proposition}
\begin{proof}
Under identity observations every memoryless strategy is observation-based, so $v$ is the characteristic function of~\cite{MuNajib26}.
\end{proof}

\begin{proposition}[Shapley properties]
\label{prop:efficiency}
$\sum_{i}\cresp_i(\varphi)=v(\AG)-v(\emptyset)=\prob_s^{\strpElm^\circ}(\varphi)-\min_{\strpElm}\prob_s^{\strpElm}(\varphi)$ (efficiency); agents that are interchangeable in $v$ receive equal contributions (symmetry); and an agent whose addition never changes $v$ receives $0$ (null player).
\end{proposition}
\begin{proof}
These are standard properties of the Shapley value. The second equality in the efficiency statement holds because $v(\AG)$ leaves no agent free to deviate, whereas $v(\emptyset)$ leaves all agents free.
\end{proof}

\begin{lemma}[Monotonicity]
\label{lem:v-monotone}
If $A\subseteq A'$, then $v(A) \le v(A')$. Hence every marginal contribution, and every $\cresp_i(\varphi)$, is non-negative.
\end{lemma}
\begin{proof}
A candidate for $v(A')$ is a profile in which the agents in $A'$ keep their realised strategies. Since $A\subseteq A'$, it is also a candidate for $v(A)$. So $v(A)$ is a minimum over a larger set. The Shapley value is a convex combination of the marginal contributions $v(A\cup\{i\})-v(A)$, which are therefore non-negative, and so is $\cresp_i(\varphi)$.
\end{proof}

\begin{remark}[Imperfect information]
\label{rem:monotone-v}
Restricting strategies to observation-based ones can only increase every $v(A)$, since fewer counterfactual alternatives are available. Because Shapley values depend on differences, an individual contribution may nevertheless rise or fall; \Cref{eg:corridor} shows both.
\end{remark}

\begin{example}
\label{eg:cr}
In \Cref{eg:model}, with $s=\icy$, every proper coalition leaves an agent free to give way, so $v(A)=0$ for $A\subsetneq\AG$ and $v(\AG)=0.36$. Hence $\cresp_1(\varphi)=\cresp_2(\varphi)=0.18$. The agents contribute equally, as they should, since each was necessary for the collision; the asymmetry lies in what they could know, which \Cref{sec:argumentation} handles. The observation constraint on agent~$1$ plays no role, because only its choice at $\icy$ matters. This is not an accident of the example.
\end{example}

\begin{proposition}[Horizon one]
\label{prop:horizon-one}
Let $k=1$. Then $v$, and hence every $\cresp_i(\varphi)$, depends on $\strpElm^\circ$ only through the distributions $\strElm^\circ_j(s)$ at $s$. The observation constraint does not affect $v$, so $\cresp_i(\varphi)$ coincides with the perfect-information degree of~\cite{MuNajib26}. All minima in $v$ are attained by pure choices at $s$.
\end{proposition}
\begin{proof}
With $k=1$, $\prob_s^{\strpElm}(\varphi)=\sum_{\jact\in d(s)}\prod_{j\in\AG}\strElm_j(s)(\jact(j))\cdot\kappa(\jact)$, where $\kappa(\jact)$ is the probability under $\delta(s,\jact)$ of a successor $s'$ with $ss'\models\varphi$. Every $\nu\in\dist(d(j,s))$ is $\strElm_j(s)$ for some $\strElm_j\in\Sigma_j$ (use $\nu$ on all of $[s]_j$, which uniformity permits), so the constraint does not restrict the minimisations. The function is affine in each $\strElm_j(s)$, so it is minimised at a vertex.
\end{proof}

\subsection{Beyond Horizon One}
\label{sec:policy}
Beyond horizon one, the observation constraint can bind, but only when an agent's choices at histories it cannot distinguish both matter. The next example shows that it can then shift contribution from one agent to another.

\begin{example}[A binding constraint]
\label{eg:corridor}
A robot (agent $2$) passes two junctions $u\sim_2w$, turning $\mathsf a$ or $\mathsf b$ at each, with memoryless strategies. A dispatcher (agent $1$, with perfect observation) can guide the robot at $u$. From $u$, $\mathsf b$ leads to a hazard, and $\mathsf a$ leads to $w$, or to the goal if the robot is guided; from $w$, $\mathsf a$ leads to the hazard and $\mathsf b$ to the goal. Let $\varphi=\F^{\le2}\mathit{hazard}$ and let the initial state be $u$. In the realised profile the dispatcher does not guide, and the robot turns $\mathsf a$ with probability $x=\frac12$.

If the robot is not guided, it reaches the hazard with probability $(1-x)+x^2$: either it turns $\mathsf b$ at $u$, or it turns $\mathsf a$ twice. This is at least $\frac34$, with equality only at $x=\frac12$. A memoryless robot that cannot tell $u$ from $w$ must use the same $x$ at both, so it cannot do better. With perfect observation it could turn $\mathsf a$ at $u$ and $\mathsf b$ at $w$, and avoid the hazard. The characteristic functions are as follows.
\begin{center}
\begin{tabular}{lcccccc}
\toprule
& $v(\emptyset)$ & $v(\{1\})$ & $v(\{2\})$ & $v(\{1,2\})$ & $\cresp_1(\varphi)$ & $\cresp_2(\varphi)$\\
\midrule
robot with $u\sim_2w$ & $0$ & $\frac34$ & $\frac12$ & $\frac34$ & $\frac12$ & $\frac14$\\
perfect observation & $0$ & $0$ & $\frac12$ & $\frac34$ & $\frac18$ & $\frac58$\\
\bottomrule
\end{tabular}
\end{center}
Here $v(\{2\})=\frac12$ because a guided robot reaches the hazard only by turning $\mathsf b$ at $u$. Under imperfect information the robot already did the best it could without guidance, so more of the contribution falls on the dispatcher, who could have compensated. Note that the minimum $v(\{1\})=\frac34$ is attained only by a randomised strategy; either pure choice reaches the hazard with certainty.
\end{example}

\paragraph{Computing the policy-level measure.}
With memoryless strategies, minima may thus require randomisation. Related problems are already hard for one agent: optimising memoryless stochastic controllers is NP-hard~\cite{VlassisLB12}, and deciding whether a memoryless randomised strategy meets a reachability threshold in a POMDP is complete for the existential theory of the reals~\cite{JungesJWQWKB18,JungesKPW21}. Positivity of $\cresp_i(\varphi)$ is nevertheless decidable. By \Cref{lem:v-monotone}, $\cresp_i(\varphi)>0$ iff $v(A\cup\{i\})>v(A)$ for some $A$. Each such comparison says that some deviation of the agents outside $A$ does better than every deviation of the agents outside $A\cup\{i\}$. It is a sentence of the first-order theory of the reals with one quantifier alternation and size polynomial in $|\MMM|$ and $k$, and hence decidable~\cite{BasuPollackRoy06}. With recall, pure strategies suffice, and the minimisation is a finite-horizon Dec-POMDP, as in \Cref{prop:contrib-complexity}.

\section{Defeasible Responsibility for Runs}
\label{sec:argumentation}

We now give a verdict on a realised run that, at each decision point, combines \emph{causation}, \emph{fault} and \emph{foreseeability}. A justification defeats blame, unless the agent's own culpable conduct brought about the justifying emergency.

\begin{figure}[t]
\centering
\begin{tikzpicture}[node distance=7mm and 7mm]
\node[bx] (rec) {retained records\\$\EEE_\adj$};
\node[bx,right=of rec] (sce) {scenarios\\$M_i$};
\node[bx,right=of sce] (hyp) {hypotheses\\$\HHH_i(M_i)$, $\Oc_j$};
\node[bx,right=of hyp] (con) {causation $\underline{\cresp}$\\fault, foreseeability};
\node[bx,below=of con] (af) {framework $\FFF_{M_i}$\\for each scenario};
\node[bx,left=of af] (ver) {verdict\\across scenarios};
\node[bx,above=of con] (std) {run $\rho$, reference model,\\thresholds};
\node[bx,above=of sce] (men) {menus $\OOO_i$};
\node[bx,below=of hyp,yshift=-13mm,xshift=22mm] (bet) {justification $\beta$,\\antecedent fault};
\draw[tr] (rec) -- (sce); \draw[tr] (sce) -- (hyp); \draw[tr] (hyp) -- (con);
\draw[tr] (con) -- (af); \draw[tr] (af) -- (ver); \draw[tr] (std) -- (con);
\draw[tr] (men) -- (sce); \draw[tr] (bet) -- (af);
\end{tikzpicture}
\caption{How the notions of \Cref{sec:argumentation} depend on one another.}
\label{fig:pipeline}
\end{figure}
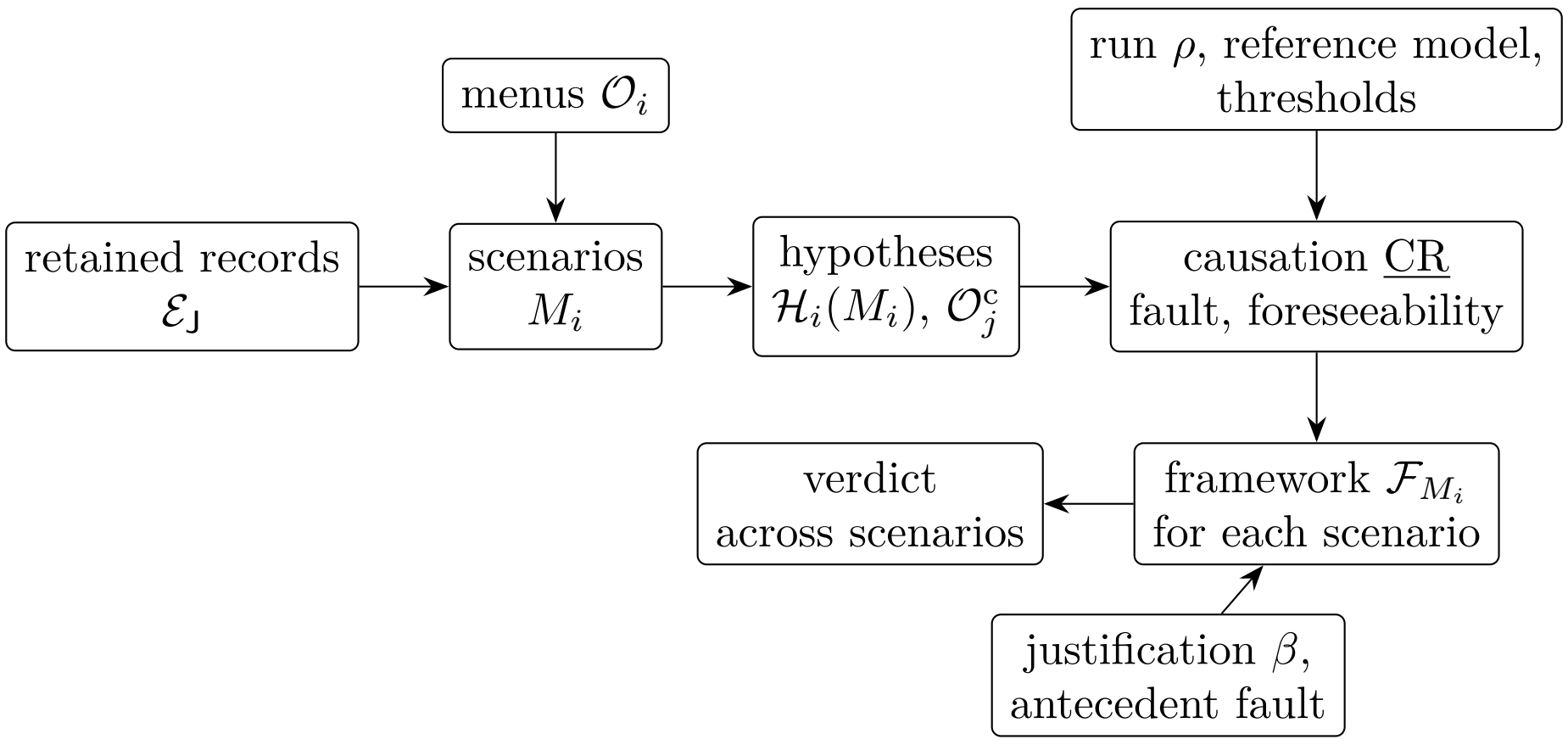

\paragraph{Roadmap.}
The adjudicator does not know what the agents could sense, so it reasons about \emph{hypotheses}: admissible observation relations that the records do not rule out. \Cref{sec:causation,sec:fault} define causation, fault and foreseeability under a given hypothesis. \Cref{sec:scenarios} turns the records into hypotheses: conflicting records are split into maximal explainable sets, the \emph{scenarios}, each with the hypotheses that explain it. \Cref{sec:verdict} builds, for each scenario, an argumentation framework in which causation supports blame, hypotheses that excuse the act attack it, and a justification may defeat it; the verdict compares the outcomes across scenarios. \Cref{sec:missing} treats records that should have been kept but are missing. \Cref{fig:pipeline} summarises how the notions depend on one another, and \Cref{tab:quantities} at the end of \Cref{sec:fault} lists what each quantity keeps fixed and what it varies.

\paragraph{The adjudicator.}
The verdict is reached by an external adjudicator $\adj$ that has no access to the agents' internals: $\adj$ knows neither the policies nor the observation relations. $\adj$ observes the realised run $\rho=s_0\,\jact_0\,s_1\cdots\jact_{k-1}\,s_k$, a history of length $k$ that satisfies $\varphi$ (\eg from accident reconstruction and event-data recorders). It also holds a set $\EEE_\adj$ of retained records, whose claimed time, claimed content, completeness flag and certification it can read; it does not know which records were produced but not retained. Finally, $\adj$ knows the environment ($S$, $d$, $\delta$, $L$) and three public standards.
\begin{itemize}
\item[(S1)] A \emph{menu} $\OOO_i$ of admissible observation relations for each agent (\eg type-approved sensor suites), each satisfying uniformity, with ${\sim_i}\in\OOO_i$.
\item[(S2)] A \emph{reference model} $(\mu,\tau)$: a prior $\mu$ over initial states with $\mu(s_0)>0$, and a memoryless profile $\tau$ describing how agents may reasonably be expected to act. Each $\tau_j(s)$ has full support on $d(j,s)$ and is observation-based under every relation in $\OOO_j$, so it presupposes no sensing that $\adj$ cannot verify. In particular, $\tau_j$ cannot react to what only some admissible sensors reveal. $(\mu,\tau)$ fixes what a reasonable agent may expect, not what any particular agent believed. The profile $\tau$ is used only to judge what was foreseeable; it is not a claim about what the agents did.
\item[(S3)] A \emph{foreseeability threshold} $\theta\in(0,1]$, a \emph{tolerance} $\epsilon\ge0$, and a \emph{justifying condition} $\beta$ (a state formula).
\end{itemize}
These standards are fixed before a case is assessed, as type approval, a standard of care and de minimis rules are fixed in law; they are not tuned to a case. That certified records are faithful is a trust assumption, which $\adj$ does not verify; uncertified records may be wrong, and $\adj$ must reason about them. Some agents may be under a \emph{retention duty} to keep certified complete records. If a required record is missing, $\adj$ draws an \emph{adverse inference}: doubts about that agent's sensing are resolved against it rather than in its favour (\Cref{sec:missing}). Until then, we consider agents not subject to one.

Let $\pi_t$ be the prefix of $\rho$ of length $t$, and let $h$ be the least $t$ such that every history of length $k$ extending $\pi_t$ satisfies $\varphi$, \ie the time at which the harm became certain; for $\varphi=\F^{\le k}\alpha$ it is at most the first time $\alpha$ holds. The \emph{decision points} are the times $t<h$. Acts at or after $h$ cannot matter, since the harm could no longer be avoided or added to. If $h=0$, the outcome was certain from the start and there is nothing to attribute.

\subsection{Causation at a Decision Point}
\label{sec:causation}
Contribution at a decision point depends on what could still be done afterwards, and hence on the agents' sensing. Fix a profile $\vec\approx$ of observation relations, either the true one or a hypothesis. Let $\Sigma^{\vec\approx}$ be the profiles of strategies with recall that are observation-based under $\vec\approx$. For a history $\pi$ of length $t<k$ with last state $s$ and $\jact\in d(s)$, let
\[
V_{\varphi,\vec\approx}(\pi,\jact)=\min_{\strpElm\in\Sigma^{\vec\approx}}\ \sum_{s'}\delta(s,\jact)(s')\,\prob^{\strpElm}(\varphi\mid\pi\,\jact\,s')
\]
be the least risk that the agents, cooperating within their sensing, could still achieve after the joint act $\jact$. Let $V_{\varphi,\vec\approx}(\pi)$ be the minimum of $V_{\varphi,\vec\approx}(\pi,\jact)$ over $\jact\in d(s)$. If $\pi$ has length $k$, let $V_{\varphi,\vec\approx}(\pi)$ be $1$ if $\pi$ satisfies $\varphi$ and $0$ otherwise.

\begin{definition}[Contribution of an act]
\label{def:act-cr}
For a decision point $t$ and $A\subseteq\AG$, let
\[
v_{t,\varphi,\vec\approx}(A)=\min\{V_{\varphi,\vec\approx}(\pi_t,\jact')\mid\jact'\in d(s_t),\ \jact'_A=(\jact_t)_A\},
\]
where $\jact_A$ is the restriction of $\jact$ to $A$.
The contribution $\cresp^{\vec\approx}_{i,t}$ of $i$'s act at $t$ is the Shapley value of $v_{t,\varphi,\vec\approx}$.
\end{definition}
Here the past $\pi_t$, the outcome and the sensing $\vec\approx$ are fixed, and $A$ keeps its realised acts at $t$; the others' acts at $t$ and all later acts vary. We drop the subscripts $\varphi,\vec\approx$ when they are clear. 

\intuition
$V(\pi_t,\jact')$ is the risk that remains after the joint act $\jact'$ if everybody does their best from then on, given what they can sense. The value $v_t(A)$ lets the agents outside $A$ also reconsider their act at $t$. So $v_t(A\cup\{i\})-v_t(A)$ is the risk that $i$'s act adds and that neither the other agents at $t$ nor anybody later could take back. For two agents,
\[
\cresp_{1,t}=\tfrac12\bigl(v_t(\{1\})-v_t(\emptyset)\bigr)+\tfrac12\bigl(v_t(\{1,2\})-v_t(\{2\})\bigr).
\]
An act is thus charged only with risk that the agents could no longer remove later. At $t=k-1$ there is no continuation, $v_t$ is the horizon-one function of \Cref{prop:horizon-one} at the realised acts, and $\vec\approx$ is irrelevant. At earlier points, sensing matters, but only for what nature draws after $t$, since the minimum is taken for the actual past. In \Cref{eg:dispatch}, a dispatcher's act contributes only if the robot acting later cannot see well enough to compensate. Since $\adj$ does not know $\vec\approx$, it credits only the contribution that holds under every admissible profile it cannot exclude (\Cref{def:framework}).

\begin{example}
\label{eg:act-cr}
In \Cref{eg:model}, let $\rho=\icy\,(\mathsf p,\mathsf p)\,\coll$ and $t=0$. If both agents proceed, the remaining risk is $V(\pi_0,(\mathsf p,\mathsf p))=0.9$; if either gives way, it is $0$. So $v_0(\AG)=0.9$ and $v_0(A)=0$ for $A\subsetneq\AG$, and each act contributes $\cresp_{i,0}=\frac12\cdot0.9=0.45$, whatever the agents could sense.
\end{example}

\begin{proposition}[Decomposition of the harm]
\label{prop:decomp}
With $\chi_t=V(\pi_{t+1})-V(\pi_t,\jact_t)$,
\[
1-V(\pi_0)=\sum_{t<h}\sum_{i\in\AG}\cresp^{\vec\approx}_{i,t}+\sum_{t<h}\chi_t .
\]
\end{proposition}
\begin{proof}
First, $V(\pi_h)=1$. If $h=k$, then $\pi_h=\rho$ satisfies $\varphi$. If $h<k$, every history of length $k$ extending $\pi_h$ satisfies $\varphi$ by the definition of $h$, so every joint act and every continuation gives $\varphi$ probability $1$.

For each $t<h$, split the change of value into a part due to the agents and a part due to nature:
\[
V(\pi_{t+1})-V(\pi_t)=\bigl(V(\pi_t,\jact_t)-V(\pi_t)\bigr)+\bigl(V(\pi_{t+1})-V(\pi_t,\jact_t)\bigr).
\]
The second part is $\chi_t$. For the first, $v_t(\AG)=V(\pi_t,\jact_t)$, since all agents keep their realised acts, and $v_t(\emptyset)=\min_{\jact'}V(\pi_t,\jact')=V(\pi_t)$. By efficiency of the Shapley value, the first part is $\sum_i\cresp^{\vec\approx}_{i,t}$. Summing over $t<h$, the left-hand sides telescope to $V(\pi_h)-V(\pi_0)=1-V(\pi_0)$.
\end{proof}
The residual $\chi_t$ is the effect of nature's draw after $t$, which no agent controls. It is non-positive in expectation. Indeed, fix $\pi_t$ and $\jact_t$, let $s'$ be drawn from $\delta(s_t,\jact_t)$, and let $\strpElm$ attain $V(\pi_t,\jact_t)$. For every $s'$, $\prob^{\strpElm}(\varphi\mid\pi_t\jact_ts')\ge V(\pi_t\jact_ts')$, because the next joint act of $\strpElm$ is a mixture of acts $\jact'$, each of which leaves a risk of at least $V(\pi_t\jact_ts',\jact')$. Taking expectations over $s'$ gives $V(\pi_t,\jact_t)\ge\mathbb{E}_{s'}[V(\pi_t\jact_ts')]$. The inequality can be strict: $V(\pi_t,\jact_t)$ uses one strategy that must serve all successors the agents cannot tell apart, whereas $V(\pi_{t+1})$ is evaluated at the successor that actually occurred. Consequently, contributions summed over a run may exceed $1-V(\pi_0)$, as in \Cref{eg:dispatch}: they measure the causal weight of individual acts rather than shares of a unit.

We call this notion \emph{residual avoidability}. Unlike but-for causation in the style of Halpern and Pearl~\cite{Halpern16}, it lets later acts vary rather than holding them fixed. If the agents acting later could still have removed the risk that an act added, the act created risk but did not cause the harm, in the spirit of the legal notion of an intervening act. This does not exonerate the earlier agent: a faulty act with foreseeable risk is reported as culpable (\Cref{def:culpable}). Nature's past draws are held at their actual values, as in structural accounts~\cite{Halpern16,ChocklerHalpern2004}, so whether a hidden draw precedes an act can change that act's contribution (\Cref{eg:dispatch}). The choice is modular: \Cref{prop:closed-verdict,prop:thresholds,prop:sound,prop:avoid,prop:retention} use only that contributions are non-negative and independent of $\theta$ and $\epsilon$, so another act-level measure with these properties can replace \Cref{def:act-cr}.

\subsection{Fault and Foreseeability}
\label{sec:fault}
Causation asks what could still have been achieved; fault asks what was reasonable to expect, judged against the reference model. Under an admissible relation $\approx$ for $i$, the agent's \emph{information} at $t$ is the set $I^\approx_{i,t}$ of histories of length $t$ with the same view under $\approx$ as $\pi_t$. Agents are thus judged by their whole observation history, and forgetting is not an excuse. The reference weight of $\pi'=s'_0\jact'_0\cdots s'_t\in I^\approx_{i,t}$ is
\[
\prob_{\mathrm{ref}}(\pi')=\mu(s'_0)\prod_{u<t}\Bigl(\prod_{j\ne i}\tau_j(s'_u)(\jact'_u(j))\Bigr)\,\delta(s'_u,\jact'_u)(s'_{u+1}).
\]
The agent's own past acts are fixed by its view, and $\prob_{\mathrm{ref}}(\pi_t)>0$ by (S2). The \emph{expected risk} of $b\in d(i,s_t)$ is
\[
R^\approx_{i,t}(b)=\min_{\strElm_i}\sum_{\pi'\in I^\approx_{i,t}}\frac{\prob_{\mathrm{ref}}(\pi')}{\prob_{\mathrm{ref}}(I^\approx_{i,t})}\,\prob^{(\strElm_i,\tau_{-i})}(\varphi\mid\pi',b),
\]
where $\strElm_i$ ranges over $i$'s strategies with recall that are observation-based under $\approx$. The last factor is the probability of $\varphi$ when $i$ plays $b$ after $\pi'$ and follows $\strElm_i$ afterwards, while the others play $\tau$. The agent is thus judged on its act given the best plan it could follow afterwards, not on what $\tau$ expects of it.

\intuition
$R^\approx_{i,t}(b)$ answers the question: ``Given everything a reasonable agent with sensor $\approx$ would have seen and done up to $t$, how likely was the outcome if it now did $b$ and was careful from then on?'' The sum averages over the pasts that such an agent could not tell apart, weighted by how plausible the reference model makes them. The other agents are \emph{not} assumed to be careful, as they are in $V$: here they act as may reasonably be expected. This is the main difference between causation and fault. Causation is ex post and optimistic about later acts; fault is ex ante and realistic about others.

\begin{definition}[Fault and foreseeability]
\label{def:fault}
Let $a=\jact_t(i)$. Agent $i$ is \emph{at fault} at $t$ under $\approx$, written $\Fault(i,t\mid\approx)$, if $R^\approx_{i,t}(b)<R^\approx_{i,t}(a)-\epsilon$ for some $b\in d(i,s_t)$. The risk was \emph{foreseeable}, written $\Fore(i,t\mid\approx)$, if $R^\approx_{i,t}(a)\ge\theta$. We call $\approx$ \emph{exculpating} for $i$ at $t$ if $\neg(\Fault(i,t\mid\approx)\land\Fore(i,t\mid\approx))$.
\end{definition}
Here $\theta$ is a de minimis threshold on foreseeable risk, and $\epsilon$ sets how much better an alternative must be before failing to take it is a fault. Mixed alternatives are unnecessary, since the risk of a mixture is the average of the risks. Neither condition is evaluated at the actual state, where a blind agent may always be outperformed; under the prior, only acts foreseeably worse than an alternative are faults.

\begin{example}
\label{eg:fault}
In \Cref{eg:model}, let $\rho=\icy\,(\mathsf p,\mathsf p)\,\coll$, $\mu(\icy)=0.25$, and let $\tau$ have every agent proceed with probability $0.6$. Proceeding carries risk $0.6\cdot0.9=0.54$ at $\icy$ and $0.18$ at $\dry$; giving way carries none. So $R_{i,0}(\mathsf p)=0.54$ if agent $i$ sees the surface, and $0.25\cdot0.54+0.75\cdot0.18=0.27$ if it is blind. With $\epsilon=0$, proceeding is a fault either way. With $\theta=0.3$, its risk is foreseeable only for an agent that sees. So at $\theta=0.3$ the blind relation is exculpating and the seeing one is not.
\end{example}

\begin{table}[t]
\centering\small
\caption{What each quantity keeps fixed and what it minimises over.}
\label{tab:quantities}
\begin{tabular}{@{}l>{\raggedright\arraybackslash}p{4.3cm}>{\raggedright\arraybackslash}p{4.4cm}>{\raggedright\arraybackslash}p{3.6cm}@{}}
\toprule
Quantity & Fixed & Minimised over & Used for\\
\midrule
$v_{s,\varphi,\strpElm^\circ}(A)$ & $s$, $\varphi$, realised strategies of $A$ & strategies of the agents outside $A$ & policy-level $\cresp_i(\varphi)$\\
$V_{\varphi,\vec\approx}(\pi,\jact)$ & $\varphi$, $\vec\approx$, past $\pi$, joint act $\jact$ & all agents' later acts & act-level contribution\\
$v_{t,\varphi,\vec\approx}(A)$ & $\varphi$, $\vec\approx$, $\pi_t$, realised acts of $A$ at $t$ & acts at $t$ outside $A$, and all later acts & $\cresp^{\vec\approx}_{i,t}$\\
$R^\approx_{i,t}(b)$ & $\varphi$, $\approx$, $i$'s view of $\pi_t$, act $b$, others play $\tau$ & $i$'s later acts & fault, foreseeability\\
$\underline{\cresp}^{M_i}_{i,t}$ & $\varphi$, scenario $M_i$ & hypotheses $\vec\approx$ & blame argument $X_{i,t}$\\
\bottomrule
\end{tabular}
\end{table}

\subsection{Records and Scenarios}
\label{sec:scenarios}

A retained record $e\in\EEE_j$ with claimed time $u<h$ is \emph{relevant}; for simplicity, later records are ignored. A relation ${\approx}\in\OOO_j$ is \emph{consistent} with a relevant record $e$ if the class of $s_u$ under $\approx$ is contained in $c(e)$, and equals it if $e$ is flagged complete. Thus a faithful record is consistent with $\sim_j$. Let $\Rec_j(\approx)$ be the set of relevant records of $j$ consistent with $\approx$, and $\Oc_j$ the set of ${\approx}\in\OOO_j$ consistent with all relevant certified records of $j$. By (S1) and faithfulness of certified records, ${\sim_j}\in\Oc_j$. If $\adj$ ever finds $\Oc_j$ empty, the trust assumption has failed: $\adj$ then treats $j$'s certified records as uncertified, but still counts them as retained, so a recorder failure is not punished.

\begin{definition}[Scenarios]
\label{def:scenario}
A \emph{scenario} for agent $j$ is a set of records $M_j=\Rec_j(\approx)$, for some ${\approx}\in\Oc_j$, that is maximal under inclusion among such sets. Its \emph{hypotheses} are $\HHH_j(M_j)=\{\approx\in\OOO_j\mid\Rec_j(\approx)=M_j\}$.
\end{definition}
A scenario is a maximal body of evidence about an agent that some admissible sensor explains, together with the sensors that explain it.

\begin{example}
\label{eg:scenario}
At the junction, let the menu of agent $2$ consist of a \emph{seeing} relation (the identity) and a \emph{blind} one ($\icy\approx\dry$). With no records, the only scenario is $\emptyset$, and both relations are hypotheses. With its frame $r_2$ showing ice, the only scenario is $\{r_2\}$, with hypothesis seeing. Add an uncertified log $d_2$, flagged complete, that claims the camera was occluded ($c(d_2)=\{\icy,\dry\}$). No admissible relation explains both. If $r_2$ is certified, $\{r_2\}$ remains the only scenario; if not, there are two, $\{r_2\}$ (seeing) and $\{d_2\}$ (blind).
\end{example}

Equivalently, scenarios are the maximal subsets of the agent's relevant records that contain its certified ones and are explained by a single admissible relation. They are thus Brewka's preferred subtheories~\cite{Brewka89}, with certified records at the higher priority. 

\paragraph{Scenarios as stable extensions.}
Scenarios can also be described in argument form, with collective attacks~\cite{NielsenP06}. Call a set of relevant records of $j$ \emph{explained} if a single relation in $\OOO_j$ is consistent with all of them. First discard the records that are not explained even on their own; they lie in no scenario (\Cref{lem:truth}(ii)). Then let $X\setminus\{e\}$ attack $e$ for every minimal unexplained set $X$ of the remaining records and every uncertified $e\in X$. We claim that a set $E$ of records is a stable extension iff it is a scenario of $j$.

To see this, note that subsets of explained sets are explained, and that the certified records together are explained, since $\Oc_j\ne\emptyset$. So every minimal unexplained set contains an uncertified record. Hence $E$ is conflict-free iff it contains no minimal unexplained set, \ie iff it is explained. Certified records are never attacked, so a stable extension contains all of them. An uncertified record $e\notin E$ is attacked by $E$ iff $X\setminus\{e\}\subseteq E$ for some minimal unexplained $X\ni e$; for explained $E$, this holds iff $E\cup\{e\}$ is unexplained. So $E$ is stable iff it is explained, contains the certified records, and cannot be extended by any record, \ie iff it is a maximal explained set containing the certified records.

\begin{lemma}[Scenarios]
\label{lem:truth}
(i) Every agent $j$ has at least one and at most $|\Oc_j|$ scenarios.
(ii) A record that no admissible relation is consistent with lies in no scenario. In particular, this holds if its claimed content excludes the state at its claimed time.
(iii) If every relevant record of $j$ inconsistent with $\sim_j$ conflicts with $\Rec_j(\sim_j)$ (no ${\approx}\in\OOO_j$ is consistent with it together with all of them), then $\Rec_j(\sim_j)$ is a scenario and $\sim_j$ is among its hypotheses. If all of $j$'s relevant records are consistent with $\sim_j$ (in particular, if they are faithful), this is $j$'s only scenario.
(iv) For $t=k-1$, fault and foreseeability at $t$ depend on $\approx$ only through the classes of $s_0,\ldots,s_t$; for $t<k-1$ they may depend on the whole relation.
\end{lemma}
\begin{proof}
(i) ${\sim_j}\in\Oc_j$, so $\Oc_j$ is non-empty, and it is finite. So the family of sets $\Rec_j(\approx)$ with ${\approx}\in\Oc_j$ is finite and non-empty and has a maximal element. Each scenario is $\Rec_j(\approx)$ for some ${\approx}\in\Oc_j$, which gives the upper bound.

(ii) A scenario has the form $\Rec_j(\approx)$, and contains only records consistent with $\approx$. If $s_u\notin c(e)$ for a record $e$ claimed at $u$, then no relation is consistent with $e$, since the class of $s_u$ always contains $s_u$.

(iii) Suppose that $\Rec_j(\sim_j)\subsetneq\Rec_j(\approx)$ for some ${\approx}\in\Oc_j$. Take $e\in\Rec_j(\approx)\setminus\Rec_j(\sim_j)$. Then $e$ is inconsistent with $\sim_j$, but $\approx$ is consistent with $e$ and with all of $\Rec_j(\sim_j)$, which contradicts the assumption. So $\Rec_j(\sim_j)$ is maximal, and $\sim_j$ is among its hypotheses by definition. If all relevant records are consistent with $\sim_j$, then $\Rec_j(\sim_j)$ contains all of them. It is then the largest set of the form $\Rec_j(\approx)$, and so the only maximal one.

(iv) The view of $\pi_t$ consists of the classes of $s_0,\ldots,s_t$ and $i$'s own acts, and determines $I^\approx_{i,t}$ and its weights. For $t=k-1$ no later act of $i$ matters, so $R^\approx_{i,t}$ depends on nothing else. For $t<k-1$, the best continuation also depends on what $i$ can distinguish at states that were not visited.
\end{proof}
The condition in (iii), which we call the \emph{conflict condition}, says that false records contradict genuine evidence. A forged record that is consistent with all genuine ones and with some admissible sensor cannot be recognised as forged from the records alone; certification addresses this case.

\begin{example}[A planted record]
\label{eg:planted}
Consider the junction of \Cref{eg:fault}, at $\theta=0.3$. Agent $1$ is blind, but its genuine frame was lost, and the only relevant record about it is a forged, uncertified record $e$ with content $\{\icy\}$. The seeing relation explains this record, so $\{e\}$ is the only scenario of agent $1$, with hypothesis seeing, and agent $1$ is blamed for a risk it could not foresee. The conflict condition fails here: there is no genuine record that the forged one contradicts. Had agent $1$ kept its frame with content $\{\icy,\dry\}$, flagged complete, no admissible relation would explain both. The condition would hold, and agent $1$ would no longer be responsible in every scenario. Had the frame also been certified, the forged record would be rejected outright.
\end{example}

\paragraph{Admissibility of uncertified records.} When assessing agent $i$, $\adj$ uses $i$'s scenarios for $i$'s own sensing, and only certified records, through $\Oc_j$, for every other agent $j$. Hence uncertified records can never shift blame onto third parties, and the verdict for $i$ ranges over $i$'s scenarios only. Two risks remain. An uncertified record planted in $\EEE_i$ can incriminate $i$ if the conflict condition fails, and an agent without a retention duty can turn ``responsible'' into ``contested'' by adding a conflicting uncertified record. Certified complete records for every time $u<h$ rule out both: they fix the relevant classes, so every uncertified record is either redundant or rejected.

\subsection{Argumentation and Verdict}
\label{sec:verdict}

\begin{definition}[Responsibility argumentation framework]
\label{def:framework}
Fix an agent $i$ not subject to an adverse inference and a scenario $M_i$ of $i$. Let $\underline{\cresp}^{M_i}_{i,t}$ be the minimum of $\cresp^{\vec\approx}_{i,t}$ over profiles with ${\approx_i}\in\HHH_i(M_i)$ and ${\approx_j}\in\Oc_j$ for $j\ne i$. The framework $\FFF_{M_i}$ contains, for each decision point $t$:
\begin{itemize}
\item a \emph{blame argument} $X_{i,t}$ for $\blame(i,\varphi)$, iff $\underline{\cresp}^{M_i}_{i,t}>0$;
\item for each ${\approx}\in\HHH_i(M_i)$ that is exculpating at $t$, a defence $N^\approx_{i,t}$ attacking $X_{i,t}$: a \emph{no-fault defence} or an \emph{unforeseeability excuse}. Relations outside $\HHH_i(M_i)$ yield defences that are refuted by the records of $M_i$, so we omit them;
\item if $s_t\models\beta$, a \emph{justification} $W_{i,t}$. It and $X_{i,t}$ rebut each other, and justifications take precedence, so only $W_{i,t}$'s attack is a defeat~\cite{Prakken2010};
\item an \emph{antecedent-fault} argument $A_{i,t}$ attacking $W_{i,t}$, if for some $u<t$ with $s_u\not\models\beta$ agent $i$ is culpable at $u$ (\ie no ${\approx}\in\HHH_i(M_i)$ is exculpating at $u$; see \Cref{def:culpable}) and its act at $u$ contributed to the emergency. This contribution is computed as in \Cref{def:act-cr}, with $\varphi$ replaced by ``$\beta$ holds at time $t$'', and minimised over the same profiles as $\underline{\cresp}^{M_i}_{i,t}$. An agent cannot rely on an emergency that its own culpable act helped bring about.
\end{itemize}
\end{definition}

\begin{figure}[t]
\centering
\begin{tikzpicture}[node distance=14mm and 22mm]
\node[st] (X) {$X_{i,t}$};
\node[st,above right=2mm and 24mm of X] (N) {$N^\approx_{i,t}$};
\node[st,below right=2mm and 24mm of X] (W) {$W_{i,t}$};
\node[st,right=of W] (A) {$A_{i,t}$};
\node[st,right=of N,dashed] (ad) {adverse inference};
\draw[tr] (N) -- (X); \draw[tr] (W) -- (X); \draw[tr] (A) -- (W); \draw[tr,dashed] (ad) -- (N);
\node[lb,left=2mm of X] {blame on the\\ground of $i$'s act at $t$};
\node[lb,above=1mm of N] {defence: under $\approx$, no fault\\or no foreseeable risk};
\node[lb,below=1mm of W] {justification:\\$\beta$ holds at $s_t$};
\node[lb,below=1mm of A] {antecedent\\fault};
\end{tikzpicture}
\caption{Arguments and defeats at a decision point $t$. There is one defence $N^\approx_{i,t}$ for each exculpating hypothesis. The adverse-inference argument (\Cref{sec:missing}) is present only if required records are missing.}
\label{fig:framework}
\end{figure}
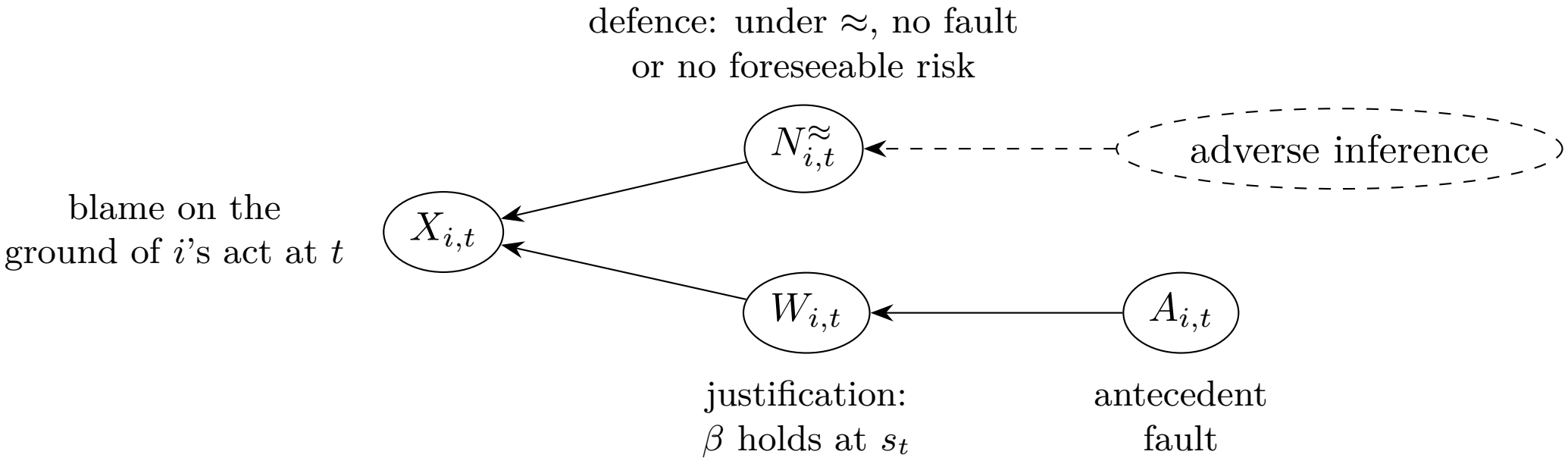

\intuition
\Cref{fig:framework} shows the arguments at one decision point. Blame needs a proven contribution: the minimum in $\underline{\cresp}$ means that the act must have mattered whatever the open questions about sensing turn out to be. The defences quantify the other way: a single admissible sensor that the records leave open, and under which the act was excusable, is enough to defeat blame. Both choices put the burden of proof on $\adj$. The antecedent-fault argument models the idea that necessity is no defence for those who brought it about.

The event ``$\beta$ holds at time $t$'' is not a formula of \Cref{def:logic}, and need not be: it is determined by the prefix of length $t$, which is all that \Cref{def:act-cr} uses. With a next operator it would be $\bigcirc^t\beta$.

\begin{definition}[Responsibility verdict]
\label{def:verdict}
Agent $i$ is \emph{responsible in scenario $M_i$} if some $X_{i,t}$ is in the grounded extension~\cite{Dung95} of $\FFF_{M_i}$. It is \emph{responsible for $\varphi$ along $\rho$}, written $\dresp_i(\varphi\mid\rho)$, if it is responsible in every scenario of $i$. Its responsibility is \emph{contested} if it is responsible in some but not all of its scenarios, and otherwise it is \emph{not responsible}. Its \emph{degree} is $\degr_i(\varphi\mid\rho)=\min_{M_i}\sum_t\underline{\cresp}^{M_i}_{i,t}$, where the sum ranges over the $t$ with $X_{i,t}$ grounded in $\FFF_{M_i}$.
\end{definition}
The verdict is sceptical across scenarios, and responsibility may rest on different grounds in different scenarios. We accept such floating conclusions~\cite{Horty02} deliberately: every resolution of the evidence supports that the agent is to blame for some act. A claim about the agent's sensing stands unless the records refute it, so the burden of proof on what the agent knew lies with $\adj$~\cite{PrakkenSartor09}; claims are limited to the public menu. A contested verdict means that blame is established on some resolutions of conflicting evidence but not on all: the agent is neither blamed nor cleared. The degree adds up contributions at different times and may exceed $1$.

\begin{proposition}[Closed form]
\label{prop:closed-verdict}
Call $W_{i,t}$ \emph{effective} if $s_t\models\beta$ and $A_{i,t}$ is absent. Then $X_{i,t}$ is grounded in $\FFF_{M_i}$ iff $\underline{\cresp}^{M_i}_{i,t}>0$, $W_{i,t}$ is not effective, and no ${\approx}\in\HHH_i(M_i)$ is exculpating at $t$.
\end{proposition}
\begin{proof}
No argument attacks $A_{i,t}$, so if present it is in the grounded extension. The only defeater of $W_{i,t}$ is $A_{i,t}$, since justifications take precedence over blame arguments. So $W_{i,t}$ is grounded iff it is present and $A_{i,t}$ is absent, \ie iff it is effective; if $A_{i,t}$ is present, $W_{i,t}$ is defeated by a grounded argument. The defences $N^\approx_{i,t}$ are unattacked, so each one present is grounded. The blame argument $X_{i,t}$ is present iff $\underline{\cresp}^{M_i}_{i,t}>0$, and its defeaters are the defences and $W_{i,t}$. It is grounded iff each of its defeaters is defeated by a grounded argument. No defence is defeated, so there must be none, \ie no ${\approx}\in\HHH_i(M_i)$ is exculpating at $t$. And $W_{i,t}$ must be absent or defeated by $A_{i,t}$, \ie not effective.
\end{proof}
Argumentation does more than restate this closed form. It resolves conflicting evidence through scenarios; it provides reinstatement, since antecedent fault defeats a justification and so reinstates blame; and it explains the verdict, since a defeated blame argument names its defeater, \ie the admissible sensing under which the act was excusable, or the justification that applied. New kinds of argument extend the framework without changing \Cref{def:verdict}.

The verdict depends on the thresholds transparently.

\begin{proposition}[Thresholds]
\label{prop:thresholds}
Fix all inputs except $\theta$ and $\epsilon$. If $i$ is responsible (in a scenario, or along $\rho$) at $(\theta,\epsilon)$, then it is so at every $(\theta',\epsilon')$ with $\theta'\le\theta$ and $\epsilon'\le\epsilon$, with no smaller degree. If $\beta=\false$ and $a=\jact_t(i)$, then $X_{i,t}$ is grounded in $\FFF_{M_i}$ iff $\underline{\cresp}^{M_i}_{i,t}>0$, $\theta\le\theta^*_t$ and $\epsilon<\epsilon^*_t$, where, with $\approx$ ranging over $\HHH_i(M_i)$,
\[
\textstyle\theta^*_t=\min_{\approx}R^\approx_{i,t}(a),\qquad \epsilon^*_t=\min_{\approx}\bigl(R^\approx_{i,t}(a)-\min_{b}R^\approx_{i,t}(b)\bigr).
\]
\end{proposition}
\begin{proof}
Let $\theta'\le\theta$ and $\epsilon'\le\epsilon$. The scenarios of $i$, their hypotheses, each $\Oc_j$, whether $i$ is subject to an adverse inference, every $\underline{\cresp}^{M_i}_{i,t}$, and every contribution to an emergency depend only on the model, the run, the records and the menus, and not on $\theta$ or $\epsilon$. We show that each remaining condition of \Cref{prop:closed-verdict} is preserved when passing from $(\theta,\epsilon)$ to $(\theta',\epsilon')$.
\begin{itemize}
\item \emph{Exculpation.} Fix $t$ and $\approx$, and let $a=\jact_t(i)$. If $R^\approx_{i,t}(b)<R^\approx_{i,t}(a)-\epsilon$ for some $b$, then $R^\approx_{i,t}(b)<R^\approx_{i,t}(a)-\epsilon'$; and if $R^\approx_{i,t}(a)\ge\theta$, then $R^\approx_{i,t}(a)\ge\theta'$. So a relation that is not exculpating at $(\theta,\epsilon)$ is not exculpating at $(\theta',\epsilon')$. Hence ``no ${\approx}\in\HHH_i(M_i)$ is exculpating at $t$'' and, under an adverse inference, ``some ${\approx}\in\Oc_i$ is not exculpating at $t$'' are both preserved.
\item \emph{Antecedent fault.} $A_{i,t}$ requires some $u<t$ with $s_u\not\models\beta$ at which $i$ is culpable and its act contributed to the emergency. At such $u$ no justification is present, so culpability at $u$ reduces to the exculpation condition of the previous item, which is preserved. The contribution does not depend on the thresholds. Hence every $A_{i,t}$ present at $(\theta,\epsilon)$ is present at $(\theta',\epsilon')$.
\item \emph{Justification.} $W_{i,t}$ is effective iff $s_t\models\beta$ and $A_{i,t}$ is absent. By the previous item, if $W_{i,t}$ is not effective at $(\theta,\epsilon)$, it is not effective at $(\theta',\epsilon')$.
\end{itemize}
By \Cref{prop:closed-verdict}, and by the corresponding characterisation under an adverse inference (\Cref{sec:missing}), every $X_{i,t}$ grounded at $(\theta,\epsilon)$ is grounded at $(\theta',\epsilon')$. Since the scenarios are unchanged, responsibility in a scenario and responsibility along $\rho$ are preserved. For the degree, the set of $t$ with $X_{i,t}$ grounded can only grow in each scenario, and every $\underline{\cresp}^{M_i}_{i,t}$ is non-negative: $v_t$ is monotone, since fixing more agents' acts leaves fewer candidates, so its Shapley values are non-negative, as in \Cref{lem:v-monotone}. Hence each sum in \Cref{def:verdict} can only grow, and so can their minimum over the same scenarios.

Now let $\beta=\false$. No justification is present, and by \Cref{prop:closed-verdict} $X_{i,t}$ is grounded iff $\underline{\cresp}^{M_i}_{i,t}>0$ and no ${\approx}\in\HHH_i(M_i)$ is exculpating at $t$. Since $d(i,s_t)$ is finite, $\min_bR^\approx_{i,t}(b)$ is attained, so $\Fault(i,t\mid\approx)$ holds iff $R^\approx_{i,t}(a)-\min_bR^\approx_{i,t}(b)>\epsilon$, and $\Fore(i,t\mid\approx)$ holds iff $R^\approx_{i,t}(a)\ge\theta$. Both hold for every $\approx$ in the finite, non-empty set $\HHH_i(M_i)$ iff $\theta\le\theta^*_t$ and $\epsilon<\epsilon^*_t$.
\end{proof}
Thus the pairs $(\theta,\epsilon)$ at which $i$ is responsible form a down-set. For $\beta=\false$, $i$ is responsible in $M_i$ exactly on $\bigcup_t\{(\theta,\epsilon)\mid\theta\le\theta^*_t,\ \epsilon<\epsilon^*_t\}$, where $t$ ranges over the decision points with $\underline{\cresp}^{M_i}_{i,t}>0$ and the critical values are computed in $M_i$. It is responsible along $\rho$ on the intersection of these sets over its scenarios. A contested verdict can therefore become a verdict of responsibility as the thresholds are lowered, but never the converse. An adjudicator can report the critical values with the verdict, showing how far it is from changing.

How does the verdict relate to the truth? The \emph{full-information verdict} uses the same conditions with the true relations as the only hypotheses: it is what $\adj$ would conclude if it could look inside the agents' sensors. The next result compares the two.

\begin{proposition}[Soundness, completeness, monotonicity]
\label{prop:sound}
Let $i$ not be subject to an adverse inference.
\begin{itemize}
\item[(i)] If the conflict condition holds for $i$, then $\dresp_i(\varphi\mid\rho)$ implies that $i$ is responsible under the full-information verdict, with at least the degree $\degr_i$.
\item[(ii)] If every scenario of $i$ has $\HHH_i(M_i)=\{\sim_i\}$, and certified records identify the others' sensing ($\Oc_j=\{\sim_j\}$ for $j\ne i$), the two verdicts coincide.
\item[(iii)] If all of $i$'s relevant records are consistent with $\sim_i$, then adding such records of $i$, or certified records of others, never removes a verdict of responsibility and never lowers $\degr_i$, provided that $i$ remains free of an adverse inference.
\end{itemize}
\end{proposition}
\begin{proof}
(i) By \Cref{lem:truth}(iii), $M^*_i=\Rec_i(\sim_i)$ is a scenario of $i$ with ${\sim_i}\in\HHH_i(M^*_i)$. Moreover ${\sim_j}\in\Oc_j$ for every $j\ne i$, so the true profile is among the profiles over which $\underline{\cresp}^{M^*_i}$ and the emergency contributions minimise. Suppose that $i$ is responsible. Then $i$ is responsible in $M^*_i$, so for some $t$:
\begin{itemize}
\item $\underline{\cresp}^{M^*_i}_{i,t}>0$, and the true contribution is at least this value;
\item no hypothesis in $\HHH_i(M^*_i)$ is exculpating at $t$, in particular not $\sim_i$;
\item $W_{i,t}$ is not effective in $M^*_i$, \ie $s_t\not\models\beta$, or $A_{i,t}$ is present in $M^*_i$.
\end{itemize}
If $A_{i,t}$ is present in $M^*_i$, there is $u<t$ with $s_u\not\models\beta$ at which $i$ is culpable in $M^*_i$ and its act contributed to the emergency. Culpability at $u$ quantifies over a set containing $\sim_i$ and involves no justification, so $i$ is culpable at $u$ under full information. The true contribution to the emergency is at least the minimum, and hence positive. So $A_{i,t}$ is present under full information, and the full-information blame argument at $t$ is grounded. For the degree, $\degr_i$ is at most the sum in $M^*_i$, whose grounds hold under full information and whose terms are at most the true contributions.

(ii) Each scenario has the form $\Rec_i(\approx)$ for each of its hypotheses $\approx$, so $\Rec_i(\sim_i)$ is the only scenario. All minima and quantifiers range over the true relations only, so the conditions coincide.

(iii) If all of $i$'s relevant records are consistent with $\sim_i$, $i$ has a single scenario (\Cref{lem:truth}(iii)), whose hypotheses are the relations consistent with all its relevant records. Adding such records of $i$, or certified records of others, keeps a single scenario for $i$ and can only shrink $\HHH_i$ and each $\Oc_j$. This can only raise the minima in $\underline{\cresp}$ and in the emergency contributions, and makes the universally quantified conditions easier to meet. Culpability, and hence the presence of antecedent-fault arguments, can only be gained, so justifications can only become ineffective. Each grounded blame argument stays grounded, with no smaller contribution.
\end{proof}
\intuition
Part~(i) says that $\adj$ never blames an agent whom a fully informed judge would clear, provided that false records are contradicted by genuine ones. The converse can fail: $\adj$ may fail to blame an agent because the evidence is too thin. Part~(ii) says when this gap closes. Part~(iii) says that, once all of an agent's records are genuine, further genuine evidence works in one direction, against the agent it describes. If there are false records about the agent, a genuine record can also help it, by contradicting them (\Cref{eg:planted}).

\begin{proposition}[Avoidability]
\label{prop:avoid}
Let $\strElm^*_i$ be an observation-based strategy with recall that, after every history $\pi_t$ of positive reference weight, chooses an act minimising $R^{\sim_i}_{i,t}$. Such a strategy exists. Suppose that $i$ follows it and is not subject to an adverse inference. If the conflict condition holds for $i$, then $\neg\dresp_i(\varphi\mid\rho)$, \ie $i$'s responsibility is at most contested. If all of $i$'s relevant records are consistent with $\sim_i$ (in particular, if they are faithful), $i$ is not responsible.
\end{proposition}
\begin{proof}
\emph{Existence.} $R^{\sim_i}_{i,t}$ depends on $\pi_t$ only through $i$'s view of it. For each view that contains a history of positive reference weight, fix one minimising act, and for every other view fix any available act. By uniformity, the available acts are the same for all histories with the same view. The result is an observation-based strategy with recall.

\emph{Verdict.} Every prefix $\pi_t$ of $\rho$ has positive reference weight by (S2). So at every decision point the act of $i$ minimises $R^{\sim_i}_{i,t}$, and no $b$ satisfies $R^{\sim_i}_{i,t}(b)<R^{\sim_i}_{i,t}(\jact_t(i))-\epsilon$, since $\epsilon\ge0$. Hence $\Fault(i,t\mid\sim_i)$ fails, and $\sim_i$ is exculpating at every $t$. By \Cref{prop:closed-verdict}, $i$ is not responsible in any scenario that has $\sim_i$ among its hypotheses, and $\Rec_i(\sim_i)$ is one if it is a scenario. By \Cref{lem:truth}(iii), it is a scenario under the conflict condition, and the only one if all of $i$'s relevant records are consistent with $\sim_i$.
\end{proof}
Avoidability holds for one designated outcome at a time. An agent can ensure that its condition holds by keeping certified complete records for every time $u<h$: any record that is inconsistent with its sensing then contradicts one of them.

\subsection{Missing Records and Evidential Voids}
\label{sec:missing}

\paragraph{Missing records.}
By \Cref{prop:sound}(iii), if all of an agent's records are consistent with its sensing, they can only count against it. So without a duty, an agent has no incentive to retain them, unless it fears false records about itself. Suppose therefore that the agents in a set $D$ are under a \emph{retention duty} to keep certified complete records at every time. If $i\in D$ and, for some $u<h$, $\EEE_\adj$ contains no certified complete record of $i$ claimed at time $u$, then $\adj$ draws an \emph{adverse inference} about $i$'s own sensing, based on its certified records only. Agent $i$ then has a single framework in place of its scenarios, obtained from \Cref{def:framework} as follows.
\begin{itemize}
\item $\HHH_i(M_i)$ is replaced with $\Oc_i$, and contributions, including those to the emergency in $A_{i,t}$, take the minimum over the others' relations in $\Oc_j$ of the \emph{maximum} over ${\approx_i}\in\Oc_i$.
\item For every ${\approx}\in\Oc_i$ that is not exculpating at $t$, an unattacked \emph{adverse-inference argument} attacks all of $i$'s defences at $t$.
\end{itemize}
Hence $X_{i,t}$ is grounded iff $\underline{\cresp}_{i,t}>0$, $W_{i,t}$ is not effective, and \emph{some} ${\approx}\in\Oc_i$ is not exculpating at $t$; culpability in $A_{i,t}$ is weakened in the same way. Indeed, if some relation in $\Oc_i$ is not exculpating at $t$, all defences are defeated by an unattacked argument; if all are exculpating, there is at least one defence, and nothing defeats it. The adverse inference is deliberately punitive, and since the agent's uncertified records play no role, it cannot be evaded by submitting them.

\begin{proposition}[Incentive to retain records]
\label{prop:retention}
For $i\in D$, withholding required certified records never makes $\dresp_i(\varphi\mid\rho)$ false where it would otherwise be true, and never lowers $\degr_i$.
\end{proposition}
\begin{proof}
Let $\EEE'_\adj\subseteq\EEE_\adj$ result from withholding certified complete records of $i$ claimed before $h$. We write $'$ for the sets computed from $\EEE'_\adj$. The sets $\Oc_j$ for $j\ne i$ are unchanged, and $\Oc_i\subseteq\Oc_i{}'$. There are three cases.

\emph{Case 1: $i$ is not subject to an adverse inference under $\EEE_\adj$, but is under $\EEE'_\adj$.} Then the verdict on $i$ under $\EEE'_\adj$ does not depend on its uncertified records. Suppose that $i$ is responsible under $\EEE_\adj$, \ie in every scenario. Take any scenario $M_i$, and let $t$ be such that $X_{i,t}$ is grounded there.
\begin{itemize}
\item No hypothesis in $\HHH_i(M_i)$ is exculpating at $t$. Since $\emptyset\ne\HHH_i(M_i)\subseteq\Oc_i\subseteq\Oc_i{}'$, some relation in $\Oc_i{}'$ is not exculpating at $t$, which is the condition under an adverse inference. (The inclusion $\HHH_i(M_i)\subseteq\Oc_i$ holds because $M_i$ contains all relevant certified records.)
\item Take any ${\approx_0}\in\HHH_i(M_i)$. For every choice of the others' relations, the maximum of the contribution over ${\approx_i}\in\Oc_i{}'$ is at least its value at $\approx_0$. So the contribution under the adverse inference is at least the minimum over the others' relations of the value at $\approx_0$, which is at least $\underline{\cresp}^{M_i}_{i,t}>0$. The same holds for contributions to the emergency.
\item By the first item applied at earlier points, culpability in $M_i$ at a point where $\beta$ fails implies culpability under $\EEE'_\adj$. So every antecedent-fault argument present in $M_i$ is present under $\EEE'_\adj$, and $W_{i,t}$ stays ineffective.
\end{itemize}
Hence $X_{i,t}$ is grounded under $\EEE'_\adj$, with at least the contribution $\underline{\cresp}^{M_i}_{i,t}$. So $i$ is responsible, and its degree is at least the sum in $M_i$, which is at least $\degr_i$ under $\EEE_\adj$. If $i$ is not responsible under $\EEE_\adj$, there is a scenario with no ground, so $\degr_i=0$ and there is nothing to show.

\emph{Case 2: $i$ is subject to an adverse inference under $\EEE_\adj$.} Then it is under $\EEE'_\adj$ as well. Existential conditions and maxima over $\Oc_i{}'$ are at least as easy to meet, and as large, as over $\Oc_i$. So every grounded blame argument stays grounded, with no smaller contribution.

\emph{Case 3: $i$ is not subject to an adverse inference under $\EEE'_\adj$.} Then for every $u<h$ a certified complete record claimed at $u$ is still retained. Being faithful, it has content $[s_u]_i$, like every withheld certified complete record claimed at $u$. So a relation is consistent with the withheld records iff it is consistent with the retained certified ones. The scenarios have the same hypotheses as before, and the verdict and the degree are unchanged.
\end{proof}
If all required records are retained, they fix the class of $s_u$ for every $u<h$. All relations in $\Oc_i$ are then consistent with the same relevant records, so $i$ has a single scenario and its verdict cannot be contested. Withholding therefore cannot improve the verdict on $i$: retaining all required records is weakly dominant for agents in $D$, as far as the verdict and its degree are concerned.

\paragraph{Evidential voids.} Resolving the uncertainty about each agent separately in its favour can leave no agent responsible, even though every reading of the evidence makes some agent responsible (\Cref{eg:dispatch}). A set $G$ of agents is \emph{jointly responsible} if, for every profile with $\approx_j$ a hypothesis of some scenario of $j$ for $j\in G$, and ${\approx_j}\in\Oc_j$ otherwise, some $i\in G$ satisfies the conditions of \Cref{prop:closed-verdict} with these relations as the only hypotheses. The joint verdict identifies no particular agent, so it does not by itself incriminate any individual. It relates to the individual verdicts as follows.
\begin{itemize}
\item \emph{Individual responsibility of a member $i\in G$ that is not subject to an adverse inference implies joint responsibility of $G$.} Take a profile as in the definition, with ${\approx_i}\in\HHH_i(M_i)$. Since $i$ is responsible in $M_i$, some $X_{i,t}$ is grounded in $\FFF_{M_i}$. The hypotheses of any scenario of $j$ lie in $\Oc_j$, so the profile is among those over which $\underline{\cresp}^{M_i}_{i,t}$ and the emergency contributions minimise. Restricting to this one profile thus keeps both positive, and keeps $\approx_i$ non-exculpating and $i$ culpable where it was. So $i$ satisfies the conditions of \Cref{prop:closed-verdict} with these relations as the only hypotheses.
\item \emph{The restriction on adverse inferences is needed.} In \Cref{eg:dispatch}, a robot under a retention duty whose record is missing is responsible by adverse inference. But $\{2\}$ is not jointly responsible, since the blind relation is still a hypothesis and excuses the robot. An adverse inference is a sanction for missing evidence, not a statement that every reading of the evidence supports.
\item \emph{If the conflict condition holds for all $j\in G$, some member of $G$ is responsible under full information.} Then $\sim_j$ is a hypothesis of a scenario of each $j\in G$ (\Cref{lem:truth}(iii)), and ${\sim_j}\in\Oc_j$ for the others. So the true profile is among those considered.
\end{itemize}

While causation without fault is excused, fault without causation is nevertheless of interest.

\begin{definition}[Culpability]
\label{def:culpable}
Agent $i$ is \emph{culpable} at $t$ in scenario $M_i$ if $W_{i,t}$ is not effective and no ${\approx}\in\HHH_i(M_i)$ is exculpating at $t$ (under an adverse inference: some ${\approx}\in\Oc_i$ is not exculpating). It is \emph{culpable but not responsible} if it is not responsible and, in every scenario, it is culpable at some $t$. If it is culpable in some scenarios but not all, its culpability is \emph{contested}.
\end{definition}
Antecedent fault only consults points where $\beta$ fails, where no justification is involved, so the definitions are well-founded. Culpability without responsibility corresponds to endangerment, as for an impaired driver whose dangerous manoeuvre another driver could still have avoided.

\Cref{tab:outcomes} summarises how the conditions combine at a single decision point in a single scenario.

\begin{table}[t]
\centering\small
\caption{Outcomes at a decision point $t$ in a scenario, for an agent not subject to an adverse inference. ``Faulty'' means that no hypothesis is exculpating.}
\label{tab:outcomes}
\begin{tabular}{@{}cccl@{}}
\toprule
$\underline{\cresp}_{i,t}>0$ & Faulty & $W_{i,t}$ effective & Outcome at $t$\\
\midrule
yes & yes & no & blame is grounded; culpable\\
yes & yes & yes & blame is defeated by the justification\\
yes & no & any & blame is defeated by an excuse\\
no & yes & no & no blame argument; culpable (endangerment)\\
no & yes & yes & no blame argument; justified\\
no & no & any & no blame argument; not culpable\\
\bottomrule
\end{tabular}
\end{table}

\subsection{Worked Examples}
\label{sec:examples}

\begin{example}[Junction]
\label{eg:verdict}
We continue \Cref{eg:fault,eg:scenario}, with the same menu for both agents, $\beta=\false$ and $\epsilon=0$. Here $h=1$ and the only decision point is $t=0$. By \Cref{eg:act-cr}, $\underline{\cresp}_{1,0}=\underline{\cresp}_{2,0}=0.45$ under every hypothesis. (The policy-level $0.18$ of \Cref{eg:cr} is the expectation of this value over the agents' acts, $0.4\cdot0.45$.) Agent $1$'s frame $r_1$, flagged complete, shows its view blocked ($c(r_1)=\{\icy,\dry\}$), and agent $2$'s frame $r_2$, flagged complete, shows ice ($c(r_2)=\{\icy\}$). Both are claimed at time $0$ and, unless stated otherwise, certified.
\begin{itemize}
\item \emph{Both frames retained.} Each agent has one scenario, with hypothesis blind for agent $1$ and seeing for agent $2$. By \Cref{prop:thresholds}, agent $1$ is responsible iff $\theta\le0.27$, and agent $2$ iff $\theta\le0.54$. At $\theta=0.3$, only agent $2$ is responsible, with $\degr_2=0.45$. At $\theta=0.2$ both are: agent $1$ knew that it was crossing an uncontrolled junction blind.
\item \emph{$\theta=0.3$, only $r_1$ retained.} Both relations are hypotheses for agent $2$, and its excuse under the blind one stands, although it did see the ice. If agent $2$ is under a retention duty, the adverse inference applies instead and $\dresp_2$ holds. It still holds if agent $2$ submits the uncertified log $d_2$ of \Cref{eg:scenario} in place of $r_2$.
\item \emph{Conflicting records.} Let $r_1$, $r_2$ and $d_2$ be retained. If $r_2$ is certified, $d_2$ is rejected and the verdict is as in the first case. If not, agent $2$ has two scenarios. At $\theta=0.3$ it is responsible under $\{r_2\}$ but not under $\{d_2\}$, so its responsibility is contested. At $\theta=0.6$ it is excused in both, and so not responsible: an agent excused however the evidence is resolved is cleared.
\end{itemize}
\end{example}

\begin{figure}[t]
\centering
\begin{tikzpicture}
\node[st] (s) at (0,0) {$\mathit{start}$};
\node[st] (g) at (0,-2.2) {rerouted};
\node[st] (l) at (4.2,1.1) {$u_L$};
\node[st] (r) at (4.2,-1.1) {$u_R$};
\node[st] (h) at (8.6,1.1) {$\mathit{hazard}$};
\node[st] (o) at (8.6,-1.1) {safe};
\draw[tr] (s) -- node[lb,left] {$\mathsf{cl}$} (g);
\draw[tr] (s) -- node[lb,above left] {$\mathsf{op}$, $\frac12$} (l);
\draw[tr] (s) -- node[lb,below left] {$\mathsf{op}$, $\frac12$} (r);
\draw[tr] (l) -- node[lb,above] {$\mathsf a$} (h);
\draw[tr] (l) -- node[lb,pos=.25,above right=-1mm and -1mm] {$\mathsf b$} (o);
\draw[tr] (r) -- node[lb,pos=.25,below right=-1mm and -1mm] {$\mathsf b$} (h);
\draw[tr] (r) -- node[lb,below] {$\mathsf a$} (o);
\draw[dashed] (l) -- node[lb,left] {blind robot} (r);
\end{tikzpicture}
\caption{The dispatcher and the robot (\Cref{eg:dispatch}).}
\label{fig:dispatch}
\end{figure}
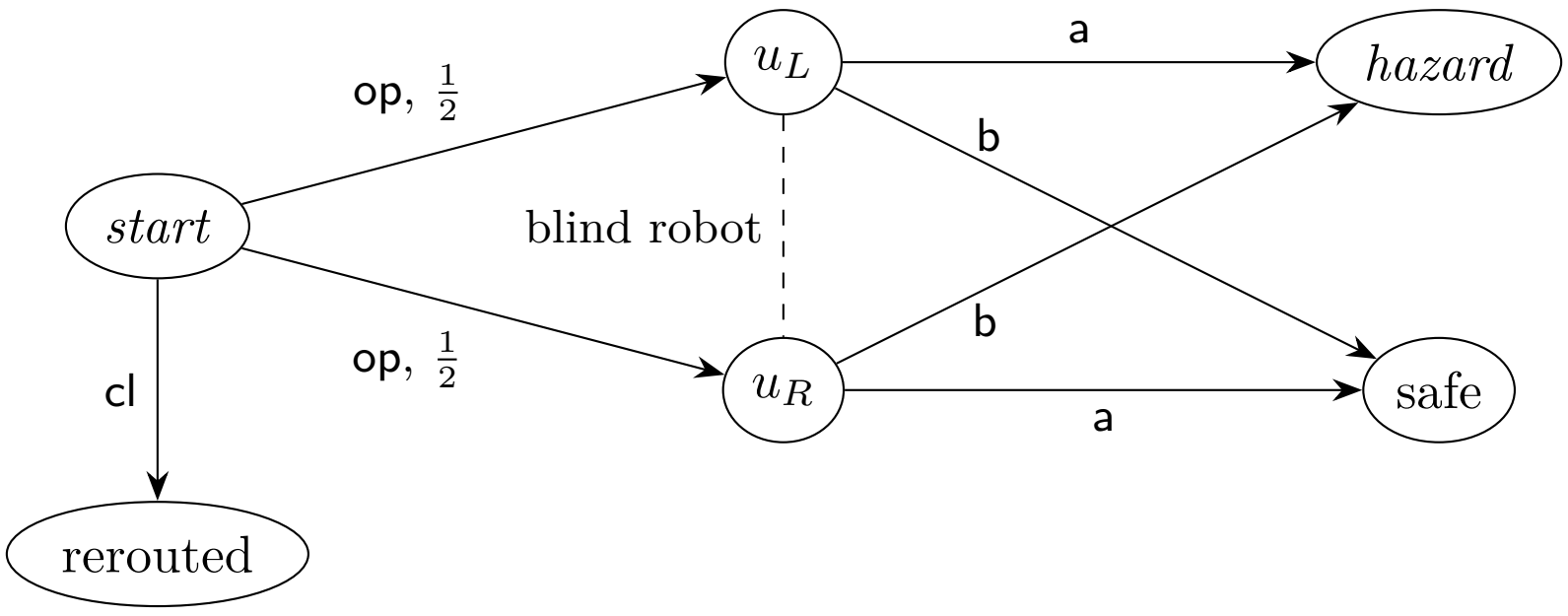

\begin{example}[Dispatcher and robot]
\label{eg:dispatch}
A dispatcher (agent $1$, whose menu contains only the identity) decides, as shown in \Cref{fig:dispatch}, at $\mathit{start}$ ($\mu(\mathit{start})=1$) whether to close a corridor ($\mathsf{cl}$, after which the robot is rerouted safely) or open it ($\mathsf{op}$). If it is opened, nature sets the corridor's layout to $u_L$ or $u_R$ with probability $\frac12$ each. There the robot (agent $2$) turns $\mathsf a$ or $\mathsf b$: $\mathsf b$ is safe at $u_L$ and $\mathsf a$ at $u_R$, and the wrong turn leads to a hazard. Each agent has a single action where the other decides. Let $\varphi=\F^{\le2}\mathit{hazard}$. The robot's menu contains \emph{seeing} and \emph{blind} ($u_L\approx u_R$); in the reference model the dispatcher opens and the robot turns $\mathsf a$, each with probability $\frac12$. The realised run is $\rho=\mathit{start}\,\mathsf{op}\,u_L\,\mathsf a\,\mathit{hazard}$, with decision points $0$ and $1$.

At $t=0$, a blind robot can do no better than guess the layout, so $V(\pi_0,\mathsf{op})=\frac12$, whereas a seeing robot could always avoid the hazard; $V(\pi_0,\mathsf{cl})=0$. If the robot is blind, $v_0(\{1\})=v_0(\{1,2\})=\frac12$ and $v_0(\emptyset)=v_0(\{2\})=0$; if it sees, $v_0\equiv0$. Hence $\cresp_{1,0}=\frac12$ if the robot is blind and $0$ if it sees. At $t=1$, $\cresp_{2,1}=1$ under both relations. Opening was a fault with foreseeable risk ($\frac12$ against $0$). The blind robot was not at fault, since both turns had expected risk $\frac12$, whereas a seeing robot would have been. Let $\theta=0.3$, $\epsilon=0$ and $\beta=\false$.
\begin{itemize}
\item Let the robot's certified record $r$, claimed at time $1$ and flagged complete, show a featureless corridor ($c(r)=\{u_L,u_R\}$). Then the dispatcher is responsible with $\degr_1=\frac12$, and the robot is excused.
\item Without $r$, $\underline{\cresp}_{1,0}=\min(\frac12,0)=0$: $\adj$ cannot show that the dispatcher's act mattered, since a seeing robot could have avoided the hazard. The robot's no-fault defence under the blind relation stands as well. Nobody is responsible, and the dispatcher is culpable but not responsible. Yet $\{1,2\}$ is jointly responsible: with a blind robot the dispatcher is responsible, and with a seeing one the robot is. If the robot is under a retention duty, the adverse inference makes it responsible ($\degr_2=1$).
\item If $r$ is uncertified and conflicts with another uncertified robot record claiming the layout was visible ($c=\{u_L\}$, flagged complete), the robot's responsibility is contested. Neither record can count against the dispatcher, for whom both robot relations remain open. So $\underline{\cresp}_{1,0}=0$, and the dispatcher remains culpable but not responsible.
\item Consider the variant in which nature fixes the layout before the dispatcher acts: $\mu$ is uniform on $\mathit{start}_L$ and $\mathit{start}_R$, which the dispatcher distinguishes and a blind robot does not. Given the actual layout, a robot turning the right way would have been safe, even if by luck. So $\cresp_{1,0}=0$, but opening was still a fault with foreseeable risk: the dispatcher is culpable but not responsible. Whether a hidden draw precedes or follows an act can thus change that act's contribution, because nature's past draws are held at their actual values.
\end{itemize}
Under the true relations (blind robot), $1-V(\pi_0)=1$ splits as $\frac12$ (dispatcher) $+\,1$ (robot) $-\,\frac12$ (residual $\chi_0$). The robot's sensing determines the dispatcher's causal contribution, and the robot's record is what establishes the dispatcher's responsibility.
\end{example}

The two examples above have no justification. The next one shows how a justification defeats blame, and how antecedent fault reinstates it.

\begin{example}[Emergency]
\label{eg:emergency}
A single driver (agent $1$, whose menu contains only the identity) chooses at $\mathit{road}$ whether to drive fast ($\mathsf f$) or slowly ($\mathsf s$). An emergency state $\mathit{em}$ follows with probability $0.8$ after $\mathsf f$ and $0.1$ after $\mathsf s$; otherwise the trip is safe. At $\mathit{em}$ the driver brakes, which leads to a crash with probability $0.5$, or swerves, which leads to a crash with probability $0.9$. Let $\varphi=\F^{\le2}\mathit{crash}$, $\mu(\mathit{road})=1$, $\theta=0.3$ and $\epsilon=0$, and let $\beta$ hold at $\mathit{em}$ only. Since the driver is alone and sees everything, there is one hypothesis, and $R_{1,t}$ coincides with $V(\pi_t,\cdot)$. We have $V(\mathit{road},\mathsf f)=0.8\cdot0.5=0.4$ and $V(\mathit{road},\mathsf s)=0.1\cdot0.5=0.05$. At $\mathit{em}$, the risk is $0.5$ for braking and $0.9$ for swerving.
\begin{itemize}
\item \emph{The driver drove slowly}, and $\rho=\mathit{road}\;\mathsf s\;\mathit{em}\;\mathit{swerve}\;\mathit{crash}$. At $t=0$ it chose the safest act, so it is not at fault, and its contribution is $0$. At $t=1$ swerving contributed $0.9-0.5=0.4$ and was a fault with foreseeable risk, so $X_{1,1}$ is present and has no excuse. But $W_{1,1}$ is present, because $\beta$ holds at $\mathit{em}$, and there is no antecedent fault. So $W_{1,1}$ defeats $X_{1,1}$, and the driver is not responsible: a bad reaction in an emergency that it did not culpably bring about is justified.
\item \emph{The driver drove fast}, and $\rho=\mathit{road}\;\mathsf f\;\mathit{em}\;\mathit{swerve}\;\mathit{crash}$. At $t=0$ the contribution is $0.4-0.05=0.35$, driving slowly was foreseeably safer, and $0.4\ge\theta$. So $X_{1,0}$ is grounded and the driver is culpable at $0$. Its contribution to the event ``$\beta$ holds at time $1$'' is $0.8-0.1=0.7>0$. Hence $A_{1,1}$ is present and defeats $W_{1,1}$, which reinstates $X_{1,1}$. The driver is responsible on both grounds, with $\degr_1=0.35+0.4=0.75$.
\end{itemize}
The second run also illustrates \Cref{prop:decomp}. We have $1-V(\pi_0)=0.95$, the contributions sum to $0.75$, and nature's draws add $\chi_0=0.5-0.4=0.1$ (the emergency occurred) and $\chi_1=1-0.9=0.1$ (the crash occurred).
\end{example}

\section{Computing Verdicts}
\label{sec:computation}

The input consists of $\MMM$, the run, the retained records, the menus, $\mu$, $\tau$ and the thresholds. We assume that they are given explicitly, with rational numbers, that $k$ is given in unary, and that $\varphi$ is of the form $\F^{\le k}\alpha$ or $\G^{\le k}\alpha$. The table of $\delta$ ranges over available joint actions.

\begin{lemma}[Records and fault]
\label{lem:poly}
The scenarios of each agent, their hypotheses, and each $\Oc_j$ can be computed in polynomial time. For each ${\approx}\in\OOO_i$ and decision point $t$, the values $R^\approx_{i,t}(b)$ can be computed in polynomial space, and in polynomial time if $t=k-1$ or $\approx$ is the identity.
\end{lemma}
\begin{proof}
\emph{Scenarios.} Checking whether a relation is consistent with a record amounts to comparing the class of $s_u$ with $c(e)$. So each $\Rec_j(\approx)$, and hence $\Oc_j$, the maximal sets, and their hypotheses, are computed in polynomial time by going through the explicit menu.

\emph{Risks.} Fix ${\approx}\in\OOO_i$ and $t$. Extend states with a flag recording whether $\alpha$ has held so far (for $\F$) or failed so far (for $\G$); the flag at time $k$ determines whether $\varphi$ holds. First, compute by forward filtering along $\rho$ the reference weight of each pair of a current state and a flag. Start from $\mu$ restricted to the $\approx$-class of $s_0$. At step $u<t$, fix $i$'s action to $\jact_u(i)$, weight the others' actions by $\tau$ and the successors by $\delta$, and keep only the successors in the $\approx$-class of $s_{u+1}$. After $t$ steps, the weight of a pair is the total reference weight of the histories in $I^\approx_{i,t}$ that end in it. The total is positive, since $\prob_{\mathrm{ref}}(\pi_t)>0$. This takes polynomial time, and the numbers have polynomial bit-size because $k$ is in unary. It conditions on every past class and every own act, and so accounts for everything the agent remembers.

The normalised weights are the initial belief of a finite-horizon POMDP for $i$, in which the others play $\tau$, $i$ observes its $\approx$-classes, and the cost is the probability that $\varphi$ holds at time $k$. This belief is sufficient, because the future depends on the past only through the current state and the flag, given that $\tau$ is memoryless. $R^\approx_{i,t}(b)$ is the optimal value when the first action is $b$, which is computable in polynomial space~\cite{PapadimitriouT87}. If $\approx$ is the identity, the agent observes the state, and it can track the flag; the problem is a Markov decision process, and backward induction takes polynomial time. If $t=k-1$, no later act remains, and $R^\approx_{i,t}(b)$ is a weighted sum.
\end{proof}

Explicit menus keep the search over claims small. If agents could claim arbitrary sensing, the adjudicator would face a combinatorial search already for fault.

\begin{theorem}[Unrestricted claims]
\label{thm:conp}
Let each $\OOO_i$ be the set of all equivalence relations on $S$ that satisfy uniformity (not listed in the input), let all retained records be certified, and let $k=1$. Deciding $\dresp_i(\varphi\mid\rho)$ is coNP-complete if $i$ is not subject to an adverse inference, and NP-complete if it is, already for one agent.
\end{theorem}
The idea is as follows. With certified records there is one scenario, and at $k=1$ contribution does not depend on sensing. All that matters about a claimed relation is the class $C$ of $s_0$: the set of states that the agent claims it could not tell from the actual one. Without an adverse inference, the agent escapes blame if \emph{some} such class excuses it, so blame is a universal statement; with an adverse inference, the quantifier flips. Finding a suitable class means choosing a subset of states with a prescribed average risk, which is where \textsc{Subset-Sum} and \textsc{Knapsack} enter.
\begin{proof}
\emph{Membership.} Since all retained records are certified, each agent has a single scenario, whose hypotheses are $\Oc_i$. With $k=1$ the only possible decision point is $t=0$; if $h=0$, the verdict is negative. The contribution at $t=k-1$ does not depend on sensing (\Cref{sec:causation}). It is computable in polynomial time: agents with a single action are null players and can be ignored, and at most $|d(s_0)|$ coalitions of the others remain. There is no earlier point, so no antecedent-fault argument arises, and $W_{i,0}$ is effective iff $s_0\models\beta$. By \Cref{lem:truth}(iv), fault and foreseeability at $t=0$ depend on a relation only through its class $C$ of $s_0$, and $R^\approx_{i,0}(b)$ is then a weighted average over $C$, computable in polynomial time. A set $C\ni s_0$ is the class of $s_0$ under some admissible relation consistent with the certified records iff
\begin{itemize}
\item $d(i,s)=d(i,s_0)$ for all $s\in C$, and
\item $C\subseteq c(e)$ for every relevant record $e$ of $i$, with equality if $e$ is flagged complete.
\end{itemize}
Both are checkable in polynomial time. They are clearly necessary, and sufficient because $C$ together with singletons for the remaining states is an equivalence relation that satisfies uniformity. Without an adverse inference, $\dresp_i(\varphi\mid\rho)$ fails iff $h=0$, the contribution is $0$, $W_{i,0}$ is effective, or some such $C$ is exculpating; guessing $C$ gives membership in coNP. Under an adverse inference, $\dresp_i(\varphi\mid\rho)$ holds iff $h=1$, the contribution is positive, $W_{i,0}$ is not effective, and some such $C$ is not exculpating; guessing $C$ gives membership in NP.

\emph{Hardness.} In both reductions there is one agent, with states $s_0,\ldots,s_m$, $\mu$ uniform on these states, and two absorbing states outside $\mathrm{supp}(\mu)$, one of them labelled $\mathit{bad}$; all states offer the same actions, so every equivalence relation satisfies uniformity. The profile $\tau$ plays all actions with equal probability in every state; it does not matter otherwise, since there are no other agents. Let $\varphi=\F^{\le1}\mathit{bad}$, $\rho=s_0\,a\,\mathit{bad}$, $\EEE_\adj=\emptyset$, $\beta=\false$ and $\epsilon=0$, and let $r_b(s)$ be the probability that $b$ leads from $s$ to $\mathit{bad}$. Every class $C\ni s_0$ is consistent with the (empty) set of records. The absorbing states have weight $0$, so we may assume $C\subseteq\{s_0,\ldots,s_m\}$. Since $\mu$ is uniform, the expected risk of $b$ under $C$ is the average of $r_b$ over $C$.

\emph{coNP-hardness without adverse inference}, from \textsc{Subset-Sum}. Let the agent not be in $D$, so that no adverse inference applies. Given positive integers $w_1,\ldots,w_m$ and $T\le\sum_jw_j$, with $T\geq 1$, is there $J\subseteq\{1,\ldots,m\}$ with $\sum_{j\in J}w_j=T$? Use actions $a,b_1,b_2$ and $Z=4\sum_jw_j$, so that all values below, and their shifts by $\epsilon\le\frac14$, lie in $[0,1]$:
\begin{itemize}
\item $r_a\equiv\frac12$;
\item for $j\ge1$, $r_{b_1}(s_j)=\frac12+\frac{w_j}{Z}$ and $r_{b_2}(s_j)=\frac12-\frac{w_j}{Z}$;
\item $r_{b_1}(s_0)=\frac12-\frac TZ$ and $r_{b_2}(s_0)=\frac12+\frac TZ$.
\end{itemize}
Let $\theta=\frac12$. Then the contribution is $r_a(s_0)-r_{b_1}(s_0)=\frac TZ>0$, and foreseeability always holds. A class $C\ni s_0$ is exculpating iff neither $b_1$ nor $b_2$ is better than $a$ on average, \ie iff $\sum_{s\in C}(r_b(s)-r_a(s))\ge0$ for both $b\in\{b_1,b_2\}$. For $b_1$ this sum is $\frac1Z\bigl(\sum_{s_j\in C,\,j\ge1}w_j-T\bigr)$, and for $b_2$ it is the negative of that. So $C$ is exculpating iff $\sum_{s_j\in C,\,j\ge1}w_j=T$, and the verdict fails iff the instance is positive. The two alternatives thus act as a pair of scales, and the agent is excused only by a class that balances them. For a fixed tolerance $\epsilon\in(0,\frac14]$, lower $r_{b_1}$ and $r_{b_2}$ by $\epsilon$ at all $s_0,\ldots,s_m$.

\emph{NP-hardness under adverse inference}, from \textsc{Knapsack}: given items with positive integer weights $w_j$ and values $v_j$, a capacity $K$ and a target value $U$, is there $J$ with $\sum_{j\in J}w_j\le K$ and $\sum_{j\in J}v_j\ge U$? Let the agent be in $D$, with no records, so that it is subject to the adverse inference and every class is a hypothesis. Use actions $a,b$, $\theta=\frac12$, and $Z$ large enough for all values below to lie in $[0,1]$, with $r_a(s_0)>0$. Set $r_a(s_j)=\frac12+\frac{v_j}{Z}$ and $r_b(s_j)=r_a(s_j)+\frac{w_j}{Z}$ for $j\ge1$, and set $r_a(s_0)=\frac12-\frac UZ$ and $r_b(s_0)=r_a(s_0)-\frac{K+1/2}{Z}$. The contribution is $\frac{K+1/2}{Z}>0$. Under a class $C\ni s_0$, fault holds iff the average of $r_b$ is below that of $r_a$, \ie iff $\sum_{s_j\in C,\,j\ge1}w_j<K+\frac12$, and since the weights are integers this means that the capacity is respected. Foreseeability holds iff the average of $r_a$ is at least $\frac12$, \ie iff $\sum_{s_j\in C,\,j\ge1}v_j\ge U$. So the verdict holds iff the instance is positive.
\end{proof}
\textsc{Subset-Sum} and \textsc{Knapsack} are only weakly NP-hard, so pseudo-polynomial algorithms for a fixed number of actions are not excluded.

Imperfect information has its greatest computational cost in contributions. For a fixed profile $\vec\approx$, $V(\pi,\jact)$ is the optimal value of a finite-horizon Dec-POMDP that starts after $\pi\,\jact$. Its cost is the probability of $\varphi$, and each agent $j$ observes its $\approx_j$-classes and its own actions.

\begin{proposition}[Contributions]
\label{prop:contrib-complexity}
For fixed $\vec\approx$, an optimal pure joint strategy attains each $V(\pi,\jact)$~\cite{OliehoekSV08}, so every $\cresp^{\vec\approx}_{i,t}$, and hence the verdict, is computable. Comparing $V(\pi,\jact)$ with a rational threshold $q$ has the following complexity:
\begin{itemize}
\item polynomial time if every relation in $\vec\approx$ is the identity or $t=k-1$;
\item in PSPACE when only one agent has a choice after $\pi$~\cite{PapadimitriouT87};
\item in NEXP in general for deciding $V(\pi,\jact)\le q$~\cite{BernsteinGIZ02} (in coNEXP for $V(\pi,\jact)\ge q$).
\end{itemize}
\end{proposition}
\begin{proof}
As in the proof of \Cref{lem:poly}, extend states with a flag that determines whether $\varphi$ holds at time $k$. Then $V(\pi,\jact)$ is the optimal value of a finite-horizon Dec-POMDP whose initial distribution is that of the successor $s'$, with the flag, after $\pi\,\jact$. An optimal pure joint policy exists for finite-horizon Dec-POMDPs~\cite{OliehoekSV08}. There are finitely many pure joint policies, so $V(\pi,\jact)$ is computable. So are the contributions, including those to an emergency, where the horizon is $t$ and the event is ``$\beta$ holds at time $t$''. By \Cref{lem:poly} and \Cref{prop:closed-verdict}, the verdict is computable.

Under identity relations every agent observes the state, so the problem is a Markov decision process over joint actions, solved by backward induction in polynomial time~\cite{PapadimitriouT87}. At $t=k-1$ no later act remains. The PSPACE and NEXP bounds are the finite-horizon POMDP and Dec-POMDP upper bounds~\cite{PapadimitriouT87,BernsteinGIZ02}. These are stated for horizons below the number of states and extend to horizons given in unary by the same guess-and-verify arguments. Values under pure strategies are rationals whose denominators divide a product of at most $k$ copies of $\ell$, where $\ell$ is the least common multiple of the input denominators. So they have polynomial bit-size and can be compared exactly.
\end{proof}
For the Shapley value itself, agents with a single available action at $s_t$ are null players and can be removed from the sum. Each of the others has at least two actions, so at most $|d(s_t)|$ coalition values are needed, which is polynomial in the size of the input.

The gap between these cases measures the price of imperfect information for the adjudicator; whether contributions inherit the general lower bounds~\cite{BernsteinGIZ02,PapadimitriouT87} is open. Since only the assessed agent's own scenarios are quantified over, a verdict requires at most $|\OOO_i|$ scenarios, each with at most $\prod_j|\OOO_j|$ hypothesis profiles, a number exponential in $n$. At $k=1$ contribution does not depend on sensing, and the verdict is polynomial given the menus.

\section{Discussion}
\label{sec:discussion}

\paragraph{What evidence and adjudication add.}
In earlier work on Shapley-based responsibility and on contribution under partial observability~\cite{MuNajib26,BaierFM21ijcai,TriantafyllouSR22}, the whole model, including what agents observe, is known. Triantafyllou et al.~\cite{TriantafyllouSR21} allow the agents' policies to be uncertain, but there are no records to argue about. Our adjudicator sees the run and the records, but neither the sensors nor the policies. Several effects follow that a fully informed analysis cannot show. An excuse ``I could not see'' stands unless the records refute it. Conflicting records can lead to a contested verdict. Uncertified records can incriminate only the agent they describe. Every reading of the evidence may make somebody responsible, although no individual can be shown to be. And unless agents fear false records about themselves, they have a reason to keep records only if missing records have consequences. \Cref{eg:verdict} shows the gap between knowing and showing: at $\theta=0.3$ both drivers contribute $0.45$ and agent~$2$ did see the ice, but it is responsible only if a record shows this, or if a retention duty makes its absence count.

\paragraph{Where the inputs come from.}
The framework has several inputs, but they play different roles. The run and the records belong to the case. The menus, the reference model, the thresholds and the justifying condition are public standards, fixed before any case is assessed.
\begin{itemize}
\item \emph{Records} correspond to event-data-recorder logs and camera frames. They are certified if, for example, they are signed and timestamped by a tamper-evident recorder.
\item \emph{Menus} correspond to type-approved sensor suites. They limit which claims about sensing are taken seriously, and \Cref{thm:conp} shows that this also matters computationally.
\item The \emph{reference model} corresponds to a standard of care: what a reasonable participant may expect of the environment and of others. Fixing it for a domain is a substantive normative task, which the framework does not solve but makes explicit.
\item The \emph{thresholds} correspond to de minimis rules. Their effect is transparent: by \Cref{prop:thresholds}, lowering a threshold never removes responsibility, and where no justification applies, the critical values at which the outcome at a decision point changes can be reported with the verdict.
\end{itemize}

\paragraph{Trust and integrity.}
No integrity or completeness is assumed for uncertified records. A record that no admissible sensor explains is discarded; records that conflict with one another lead to several scenarios; and a false record that conflicts with nothing is taken at face value, which can harm only the agent it describes (\Cref{eg:planted}). Certified records are trusted, and all results that mention $\Oc_j$ depend on this. The trust assumption can be refuted, when $\Oc_j$ turns out empty, but it cannot be verified from the records.

\paragraph{Residual avoidability.}
Charging an act only with risk that could no longer be removed is a choice. If the agents acting later, given their sensing, could still have removed the risk that an act added, the act contributes nothing, although its agent may still be culpable. One alternative is to charge acts with the risk they add under reasonable continuations, \ie under $\tau$ rather than under optimal play. Another is to average over pasts that the agents could not distinguish, which would remove the dependence on hidden past draws seen in the last item of \Cref{eg:dispatch}. The argumentation layer does not depend on this choice. \Cref{prop:closed-verdict,prop:thresholds,prop:sound,prop:avoid,prop:retention} use only that contributions are non-negative, that they do not depend on $\theta$ or $\epsilon$, and that uncertainty about sensing is resolved by minima and maxima over hypotheses. Another act-level measure with these properties can thus replace \Cref{def:act-cr}.

\paragraph{Memory.}
Agents are judged by their whole view. An agent that observed ice two steps ago and sees nothing now is treated as knowing that there was ice. An implemented policy may be memoryless, but forgetting is then a design decision and not an excuse.

\section{Related Work}
\label{sec:related}

\paragraph{Causal contribution and responsibility in games.}
Mu and Najib~\cite{MuNajib26} introduce the counterfactual, Shapley-based causal degree that $\cresp_i(\varphi)$ generalises (\Cref{prop:conservative}). Their model assumes perfect information and does not ask when a contribution warrants blame. Mu, Najib and Oren~\cite{MuNO25} introduce PATL+R, a probabilistic ATL with causal-responsibility modalities and responsibility-aware equilibria, again under perfect information. 
Shapley-style responsibility has also been studied in parameterised Markov models~\cite{BaierFM21aaai}. Triantafyllou et al.\ study actual causality and responsibility in Dec-POMDPs~\cite{TriantafyllouSR22}, and blame in multi-agent Markov decision processes when the agents' policies are only known to lie in an uncertainty set~\cite{TriantafyllouSR21}. Their \emph{Blackstone consistency}, by which this uncertainty must not increase an agent's blame, is close in spirit to our burden of proof; our uncertainty concerns sensing, and is resolved by arguing from records. Closest to us, Baier et al.~\cite{BaierFM21ijcai} define backward responsibility along a play of an extensive-form game of imperfect information, separating \emph{strategic} responsibility, which depends on what players knew, from \emph{causal} responsibility, which may be borne unknowingly. Our fault and contribution conditions play similar roles in stochastic games, with fault judged under a public prior and decided from records. None of these works treats excuses as defeasible or reasons about conflicting evidence.

\paragraph{Responsibility under imperfect information.}
Strategic responsibility in concurrent games under imperfect information is studied by Yazdanpanah et al.~\cite{Yazdanpanah19} in a non-probabilistic setting, where coalitional responsibility rests on what coalitions could have ensured with uniform strategies and is shared by a Shapley value. 
Gladyshev et al.~\cite{Gladyshev2026} hold a group responsible for \emph{taking a risk} if a harmful event's probability exceeds a threshold while the group knew of actions keeping it below, whether or not the event occurs; our verdict is individual and conditional on occurrence.
Naumov and Tao~\cite{NaumovTao20} give an epistemic logic in which a coalition is blameworthy for an outcome that holds if it knew how to prevent it; Friedenberg and Halpern~\cite{FriedenbergHalpern19} define blameworthiness for groups, under the agents' beliefs, and apportion it among their members.
Chockler and Halpern~\cite{ChocklerHalpern2004} define blame as expected degree of responsibility under the agent's epistemic state; our fault condition is similarly ex ante and expectation-based, but we keep it separate from the ex post contribution measure and use it as a defeasible condition rather than a degree. Halpern and Kleiman-Weiner~\cite{HalpernKleimanWeiner2018} relate blameworthiness and intention under epistemic uncertainty, and Alechina et al.~\cite{AlechinaHL17} apply structural causality, responsibility and blame to failures of team plans. K\"unnemann et al.~\cite{KunnemannEB19} verify accountability in security protocols, identifying the parties whose deviations caused a violation. Braham and van Hees analyse moral responsibility in terms of agency, causal contribution and avoidance~\cite{BrahamVanHees2012}, and hold overdeterminers responsible; they also study when collective outcomes leave responsibility voids~\cite{BrahamVanHees18}. In our setting, the fault of an overdeterminer depends on the reference model: if the others' acts are uncertain under $\tau$, its act can be foreseeably worse than an alternative even if, on the realised run, others would have caused the outcome anyway. 
Yazdanpanah et al.~\cite{Yazdanpanah2022} survey open challenges.
Unlike these accounts, ours separates what an agent knew from what an external adjudicator can show from records.

\paragraph{Argumentation.}
Within a scenario we use grounded semantics~\cite{Dung95} with ASPIC+-style preferences~\cite{Prakken2010}. Argumentation about evidence goes back to schemes for testimony and generalisations~\cite{BexPRW03}. Conflicting evidence is resolved as in preferred subtheories~\cite{Brewka89}, which can be encoded with collective attacks~\cite{NielsenP06}; preference-based frameworks over inconsistent bases~\cite{AmgoudC02} are an alternative. Closest in the legal domain, Pisano et al.\ model cause-in-fact~\cite{PisanoPSL25} and the conditions under which it is legally relevant~\cite{PisanoPS26} by structured argumentation over defeasible causal rules. There, foreseeability is a predicate in the legal rules; here, it is computed from a stochastic game and depends on what the agent could sense. Concurrently, Du and Chen~\cite{DuChen26} audit multi-agent systems from tamper-evident records of inter-agent messages: they grade actual causation, check for breaches of registered duties, and report intervals of responsibility when records are missing. Their records concern messages, whereas ours concern perception and may be uncertified and in conflict. What is specific to our setting is that the evidence concerns agents' sensing, and that the burden of proof~\cite{PrakkenSartor09} is split by provenance: uncertified records may incriminate only their own agent. 

\section{Conclusion and Future Work}
\label{sec:conclusion}

We separated how much an agent contributed to an undesirable outcome from whether it is to blame, under imperfect information and for multi-step runs. Sensing shapes both: it limits what later agents could do to remove the risk an act created, and what an agent could foresee when acting. An external adjudicator decides from the run and the records alone, and conflicting records yield scenarios and contested verdicts. Under the stated conditions, the verdict is sound, can be avoided by acting optimally, and gives agents an incentive to keep records.

Alternatives to residual avoidability deserve study, such as charging acts with the risk they add under reasonable continuations, or averaging over pasts that the agents could not distinguish. Future work also includes verdicts that are robust to sets of priors, conduct norms that trade risk against goals, culpable ignorance (an agent that could have looked but did not), graded reliability of records, for instance through probabilistic argumentation~\cite{LiON11}, lower bounds, and an implementation. \Cref{prop:avoid} is a first forward-looking result: before acting, an agent can choose a strategy that avoids responsibility. Lifting the verdict into a strategic logic such as PATL+R~\cite{MuNO25}, so that coalitions can reason about avoiding responsibility, is a natural next step.

\section*{Acknowledgements}
Chunyan Mu acknowledges support from the University of Aberdeen research leave project ``Responsibility-aware Trustworthy AI'' and the National Decommissioning Centre (NDC) project ``Decision-Making for Oil \& Gas Decommissioning: A Formal AI-Driven Approach''.

\appendix
\section{Notation}
\label{app:notation}
\begin{center}
\small
\begin{tabular}{@{}l>{\raggedright\arraybackslash}p{9.6cm}l@{}}
\toprule
Symbol & Meaning & Defined in\\
\midrule
$\sim_i$, $[s]_i$ & agent $i$'s true observation relation, and the class of $s$ & \Cref{def:csg}\\
$d(i,s)$, $\delta$ & available actions, transition function & \Cref{def:csg}\\
$\strElm_i$, $\strpElm$ & strategy, profile & \Cref{def:strategy}\\
$\EEE_i$, $\EEE^{\mathrm c}$, $c(e)$ & records of agent $i$, certified records, claimed content & \Cref{def:model}\\
$\varphi$, $k$ & undesirable outcome and its bound & \Cref{def:logic}\\
$\prob^{\strpElm}(\varphi\mid\pi)$ & probability of $\varphi$ after $\pi$ under $\strpElm$ & \Cref{def:prob}\\
$v$, $\cresp_i(\varphi)$ & policy-level characteristic function and contribution & \Cref{def:cr}\\
$\adj$, $\rho$, $\EEE_\adj$ & adjudicator, realised run, retained records & \Cref{sec:argumentation}\\
$\OOO_i$ & menu of admissible observation relations & (S1)\\
$\mu$, $\tau$ & prior and reference profile & (S2)\\
$\theta$, $\epsilon$, $\beta$ & foreseeability threshold, tolerance, justifying condition & (S3)\\
$h$, $\pi_t$ & time at which the harm became certain, prefix of $\rho$ of length $t$ & \Cref{sec:argumentation}\\
$V(\pi,\jact)$, $V(\pi)$ & least risk still achievable & \Cref{sec:causation}\\
$v_t$, $\cresp^{\vec\approx}_{i,t}$ & act-level characteristic function and contribution & \Cref{def:act-cr}\\
$\chi_t$ & effect of nature's draw after $t$ & \Cref{prop:decomp}\\
$I^\approx_{i,t}$, $R^\approx_{i,t}(b)$ & information of $i$ at $t$, expected risk of $b$ & \Cref{sec:fault}\\
$\Rec_j(\approx)$, $\Oc_j$ & records consistent with $\approx$, relations consistent with the certified records & \Cref{sec:scenarios}\\
$M_j$, $\HHH_j(M_j)$ & scenario, its hypotheses & \Cref{def:scenario}\\
$\FFF_{M_i}$ & argumentation framework of a scenario & \Cref{def:framework}\\
$X_{i,t}$, $N^\approx_{i,t}$, $W_{i,t}$, $A_{i,t}$ & blame argument, defence, justification, antecedent fault & \Cref{def:framework}\\
$\dresp_i(\varphi\mid\rho)$, $\degr_i$ & verdict of responsibility, its degree & \Cref{def:verdict}\\
$D$ & agents under a retention duty & \Cref{sec:missing}\\
\bottomrule
\end{tabular}
\end{center}

\bibliographystyle{plainnat}
\bibliography{refs}

\end{document}